\documentclass[10pt,twocolumn,letterpaper]{article}

\usepackage[pagenumbers]{cvpr} 

\usepackage{colortbl}
\usepackage{amsthm}
\newtheorem{proposition}{Proposition}

\definecolor{cvprblue}{rgb}{0.21,0.49,0.74}
\usepackage[pagebackref,breaklinks,colorlinks,allcolors=cvprblue]{hyperref}

\def\confName{CVPR}
\def\confYear{2027}

\title{ArbiterVLN: Bounded Test-Time Arbitration for Vision-and-Language Navigation}

\author{Haoyu Wang$^{1}$ \qquad Haitao He$^{2}$ \qquad Qinggang Meng$^{1}$\\
$^{1}$Department of Computer Science, Loughborough University, United Kingdom\\
$^{2}$School of Architecture, Building, and Civil Engineering, Loughborough University, United Kingdom\\
{\tt\small \{h.wang12, h.he, q.meng\}@lboro.ac.uk}
}

\begin{document}
\maketitle
\begin{abstract}
Vision-and-Language Navigation (VLN) policies built on large vision-language models can still fail by taking a wrong turn or stopping in the wrong place.
Correcting such errors typically requires retraining the policy.
We introduce ArbiterVLN, which improves a frozen VLN policy at test time through bounded arbitration.
At each decision step, the action chunk generated by the policy itself competes against a small library of alternative action chunks, and two trained critics evaluate these candidates.
The Move Critic is a small language model that receives the same instruction and observations as the policy, along with the policy's hidden states.
It estimates how many actions would remain to the goal after each candidate movement.
The Stop Critic predicts the probability that stopping at the current position would succeed.
ArbiterVLN uses the policy's likelihoods as a prior, and the critics may raise or lower the likelihood of each candidate only within a bounded range. 
A choice whose prior clearly leads the others is never overturned.
Both critics are trained on the policy's own trajectories from only 7,705 episodes, a quarter of the R2R-CE and RxR-CE training datasets.
For each policy, we measure the gap between its two highest candidate scores on these trajectories. We use the same percentile of these gaps across policies to set each policy's adjustment bound without additional labels.
On the val-unseen splits of R2R-CE and RxR-CE, ArbiterVLN improves the success rates of three frozen policies by 1.9--4.4 percentage points.
Code is available at \url{https://github.com/HYW1083/ArbiterVLN}.
\vspace*{-12pt}
\end{abstract}
    
\section{Introduction}
\label{sec:intro}

\begin{figure}[t]
  \centering
  \includegraphics[width=\linewidth,trim={96 198 439 168},clip]{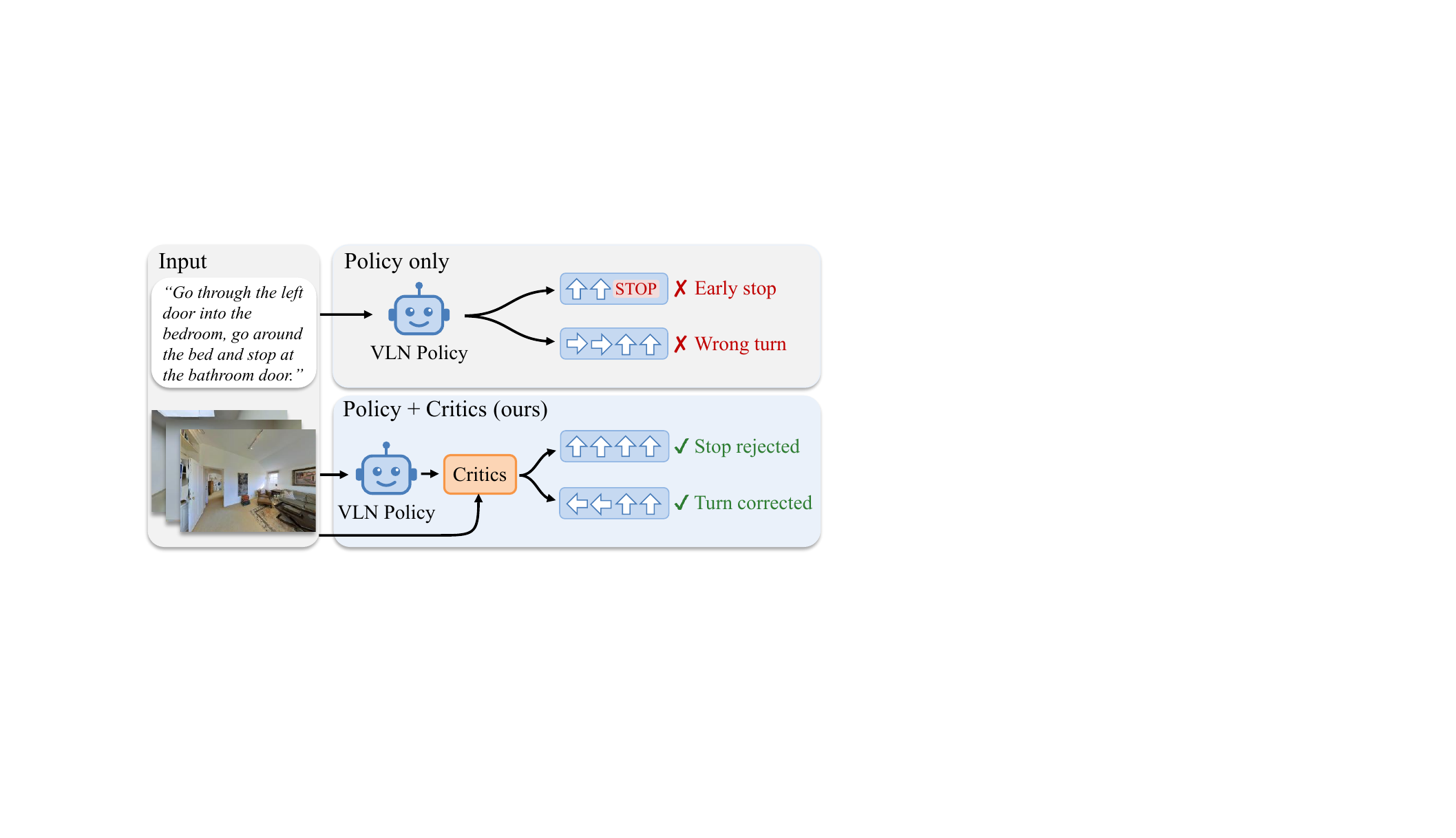}
  \caption{\textbf{A frozen VLN policy versus the same policy with critics.}
    Following its own top choice, the policy can stop too early or take a wrong turn.
    ArbiterVLN adds critics that check the candidates of the policy: they reject premature stops and correct wrong moves, overriding the policy only when its preference is weak.}
  \label{fig:teaser}
\end{figure}

In Vision-and-Language Navigation in Continuous Environments (VLN-CE)~\cite{DBLP:conf/cvpr/AndersonWTB0S0G18,DBLP:conf/eccv/KrantzWMBL20}, an agent follows a natural language instruction through an unseen indoor scene and must stop near the goal it describes.
Recent methods build the navigation policy on a vision language model that generates the next few actions from the instruction and the observations so far~\cite{DBLP:conf/rss/ZhangWXZHF0ZW24,ZhangJ-RSS-25,DBLP:conf/icra/WeiWYWMZCWCLP26}, and the agent executes whatever the policy generates, without any check before execution (\cref{fig:teaser}).
Suppose the instruction reads ``pass the first door and stop by the second one''.
If the policy emits \texttt{STOP} at the first door, the episode ends there; if it takes a wrong turn, every later observation changes, and a policy that has left the route can still continue in the wrong direction with high confidence.
This raises the question we study: \textbf{can we judge whether the action that the policy prefers is worth executing, and correct it at test time without retraining the policy?}

We first measure how much of this correction is possible for a trained policy.
On R2R-CE val-unseen, we freeze StreamVLN~\cite{DBLP:conf/icra/WeiWYWMZCWCLP26} and form a candidate set consisting of its proposed chunk, \texttt{STOP} and a few short move chunks such as moving straight ahead or turning before moving forward.
An oracle uses the true goal location and the navigation mesh to estimate how many actions each candidate would require in total to reach the goal and stop successfully.
However, the chunk generated by StreamVLN is the best candidate in only 24.6\% of the decisions.
When the oracle may change the choice only where the preference of the policy is weak, it changes 5.5\% of the executed actions and raises the success rate from 56.82\% to 81.78\%, recovering 509 of the 794 failures.
Most failures thus come from a few wrong choices rather than from missing actions.
At deployment the agent must find these choices from the instruction and its own observations.

Without the oracle, correction faces three difficulties.
First, the policy does not recognize its own mistakes.
A policy trained by imitation that makes an error can drift into unfamiliar states, where its errors compound~\cite{DBLP:journals/jmlr/RossGB11}.
Once VLN models deviate from the route, they rarely recover~\cite{DBLP:conf/aaai/YuLYZFZD26}; StreamVLN succeeds in only 6.4\% of the episodes in which it leaves the reference path by more than 3\,m.
The policy remains overconfident in these off-route states as neural networks typically are on out-of-distribution inputs~\cite{DBLP:conf/cvpr/0001AB19,DBLP:conf/icml/GuoPSW17}.
Its confidence thus provides no reliable signal of its own errors.
Second, \texttt{STOP} is irreversible, meaning that a single decision can end the episode: 89.3\% of the failures of StreamVLN end with its own \texttt{STOP} outside the success radius.
Third, a natural remedy is to judge the candidates with a separately learned evaluator, as VLN methods do when they rescore candidate routes~\cite{DBLP:conf/nips/FriedHCRAMBSKD18,DBLP:conf/eccv/MajumdarSLAPB20} and robot policies do when they execute the action that a value function or verifier ranks highest~\cite{DBLP:conf/corl/NakamotoMKL24,kwok2025robomonkey}.
This evaluator makes mistakes as well, and executing the candidate it ranks highest amplifies its errors since the top-scored candidate is often one whose score is overestimated~\cite{DBLP:conf/icml/GaoSH23,DBLP:journals/corr/abs-2110-14168,DBLP:conf/nips/KumarZTL20}.
In navigation, a correct intervention can prevent a premature stop, but a wrong one can make the agent miss a goal it would have reached.
The question is thus not only which candidate the evaluator prefers, but how far its judgment should be allowed to change the choice of the frozen policy.

\begin{figure*}[t]
  \centering
  \includegraphics[width=\textwidth,trim={43 132 14 103},clip]{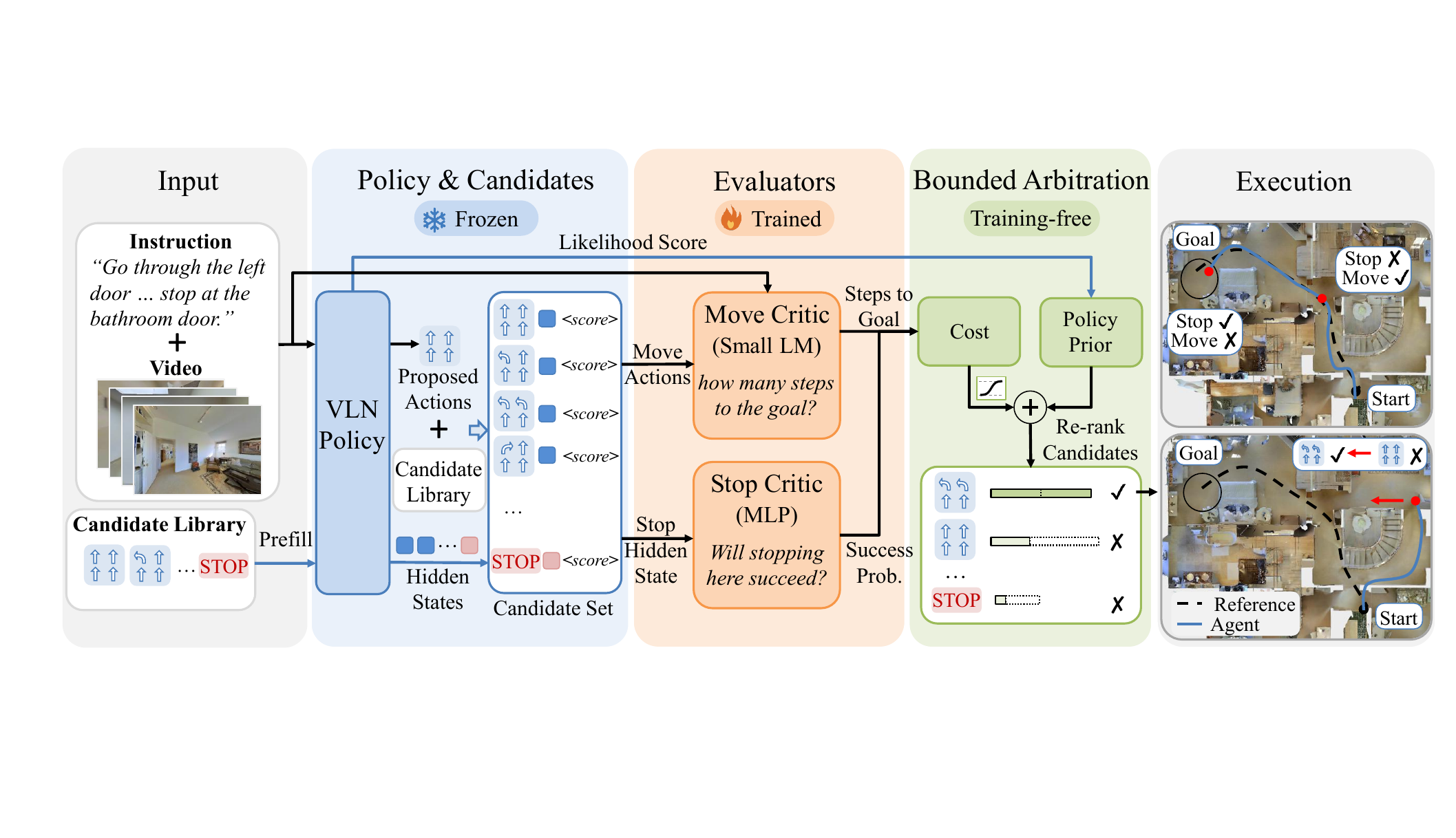}
    \caption{\textbf{Overview of ArbiterVLN.}
      The frozen VLN policy proposes an action chunk and scores it and the candidates of a fixed library by their likelihoods.
      Two trained evaluators assess the candidates.
      The Move Critic uses the instruction and video history to estimate how many steps the agent would need to reach the goal after each move candidate.
      The Stop Critic reads the hidden state of each candidate containing \texttt{STOP} and predicts whether the agent would stop within the success radius.
      A training-free bounded arbitration converts these estimates into candidate costs and shifts each likelihood score only within a fixed range.
      It first decides whether to stop and otherwise re-ranks the move candidates.
      The bound allows arbitration to override only weak policy preferences.
      The examples on the right show ArbiterVLN preventing a premature stop (top) and correcting a wrong turn (bottom).}
  \label{fig:framework}
\end{figure*}

To answer this question, we propose ArbiterVLN.
While keeping the navigation policy frozen, ArbiterVLN evaluates candidate action chunks at test time and decides which one to execute (\cref{fig:framework}).
Our main contributions are as follows.

\begin{itemize}
  \item \textbf{Bounded Arbitration.}
  ArbiterVLN evaluates the action chunk proposed by the policy together with a set of alternative chunks.
  The Move Critic estimates how many actions each move candidate would take in total to reach the goal.
  The Stop Critic predicts whether each stop candidate would succeed.
  ArbiterVLN adjusts the policy's likelihoods of the candidates according to these predictions, keeping each change within a bounded range.

  \item \textbf{Margin-Quantile Calibration.}
  Different policies assign likelihoods of different scales to the candidates, so each policy needs its own range.
  We show that the critics can change the top choice of the policy only if its margin over the runner-up is at most twice the range.
  We therefore measure this margin on the policy's own training trajectories and take half of a quantile of its distribution as the range of that policy.
  We use the same quantile for all policies, so we do not need to tune the bound separately for each one.

  \item \textbf{Data-efficient gains across policies.}
  We train the critics on the policy's own trajectories from only a quarter of the R2R-CE and RxR-CE training episodes.
  On the val-unseen splits of both benchmarks, ArbiterVLN improves the success rates of StreamVLN, Uni-NaVid~\cite{ZhangJ-RSS-25} and CorrectNav~\cite{DBLP:conf/aaai/YuLYZFZD26} by 1.9--4.4 points.
  For CorrectNav, which has the highest baseline success rate, success rises from 65.4\% to 68.0\% on R2R-CE and from 69.8\% to 72.9\% on RxR-CE.
\end{itemize}

\section{Related Work}
\label{sec:related_work}

\paragraph{Vision-and-language navigation and error correction.}
Prior work has explored how an agent can detect and correct deviations while following an instruction.
The Self-Monitoring~\cite{DBLP:conf/iclr/MaLWAKSX19} and Regretful~\cite{DBLP:conf/cvpr/MaWAXK19} agents use the estimated instruction progress to guide action selection and to decide when to backtrack, respectively.
Tactical Rewind~\cite{DBLP:conf/cvpr/KeLBHGLGCS19} corrects the route by backtracking search.
Later methods navigate with explicit maps~\cite{DBLP:journals/pami/AnWWWHHW25,an2022bevbert} or generate actions with video VLMs~\cite{DBLP:conf/rss/ZhangWXZHF0ZW24,ChengA-RSS-25,ZhangJ-RSS-25,DBLP:conf/icra/WeiWYWMZCWCLP26}.
These VLM policies still struggle to recover once they leave the route~\cite{DBLP:conf/aaai/YuLYZFZD26}.
Among training-time remedies, DAgger~\cite{DBLP:journals/jmlr/RossGB11} collects expert actions in the states that the policy actually visits.
CorrectNav~\cite{DBLP:conf/aaai/YuLYZFZD26} continues training on correction samples generated from the erroneous trajectories of the policy.
AwareVLN~\cite{DBLP:conf/cvpr/GuoXLLYCZFZL26} trains the policy to check its navigation progress at critical moments.
FSTTA~\cite{DBLP:conf/icml/0002YX24} and ATENA~\cite{DBLP:conf/nips/KoKOYLJKK25} instead update the policy parameters during deployment, and ATENA also requires success or failure feedback.
ArbiterVLN keeps the policy parameters fixed and requires no feedback from a human.
It corrects errors before each action chunk is executed.

\paragraph{Test-time verification and candidate selection.}
Test-time verification methods choose among the candidate actions of a policy during deployment.
V-GPS~\cite{DBLP:conf/corl/NakamotoMKL24} reranks actions sampled from a generalist robot policy with a value function learned by offline RL.
RoboMonkey~\cite{kwok2025robomonkey} and CoVer-VLA~\cite{DBLP:conf/eccv/KwokZXLMFP26} train verifiers and select the highest-scoring candidate among the samples of the policy.
In these methods the policy only proposes candidates and the verifier makes the final choice.
Stronger selection against an imperfect verifier can lower the true performance~\cite{DBLP:conf/icml/GaoSH23,DBLP:conf/corl/NakamotoMKL24}.
Other methods add a weighted verifier score to the log-probability of the policy.
Speaker-Follower~\cite{DBLP:conf/nips/FriedHCRAMBSKD18} reranks candidate routes by combining the log-probabilities of a speaker and a follower.
SVA~\cite{xie2026lookleapdistillingtree} combines an uncertainty-regularized Q-value with the log-probability of the policy.
In recent VLN work, VerNav~\cite{wang2026vernavverifierfirstlowlatencyvisionandlanguage} replaces step-by-step generation with batched action verification to reduce latency.
ArbiterVLN limits how much the critics can adjust each candidate's log-probability, so they can override only weak policy preferences.

\section{Method}
\subsection{Problem statement}
\label{sec:problem}

We first formalize the task of Vision-and-Language Navigation in Continuous Environments (VLN-CE)~\cite{DBLP:conf/eccv/KrantzWMBL20}.
In each episode, the agent is initialized at a start pose in an unseen indoor environment and is given a natural-language instruction $\mathcal{I}=(w_1,\dots,w_l)$ that describes a route to a goal location.
The agent acts with four discrete actions $\mathcal{A}=\{\texttt{FORWARD},\texttt{LEFT},\texttt{RIGHT},\texttt{STOP}\}$: \texttt{FORWARD} moves it forward by 0.25\,m, \texttt{LEFT} and \texttt{RIGHT} rotate it in place by $15^\circ$, and \texttt{STOP} ends the episode.
It counts as a success only if the agent executes \texttt{STOP} within a geodesic distance of 3\,m from the goal.

Most existing methods address this task by training a navigation policy $\pi_\theta$, which is typically built upon vision-language models~\cite{DBLP:conf/rss/ZhangWXZHF0ZW24,DBLP:conf/icra/WeiWYWMZCWCLP26}.
At decision step $t$, the policy generates a sequence of actions as text
tokens conditioned on its context $h_t$. This context includes the
instruction and the visual history retained by the policy.
The sequence of actions the policy selects for execution before its next
decision is called an \emph{action chunk} and is denoted by $c_t^\pi$.
We consider a trained policy as given, and our goal is to improve its decision-making at test time without updating $\theta$: at each step $t$, we only use the information already available to the policy to determine the chunk $c_t$ to be executed, and $c_t$ can differ from $c_t^\pi$.

\subsection{Scoring candidates with the frozen policy}
\label{sec:scoring}

\paragraph{Candidate set.}
We select $c_t$ from the candidate set $\mathcal{C}_t=\{c_t^\pi\}\cup\mathcal{L}$, where $\mathcal{L}$ is a fixed library of short chunks, so that the policy's own decision always remains available.
For StreamVLN~\cite{DBLP:conf/icra/WeiWYWMZCWCLP26}, $\mathcal{L}$ holds 9 move chunks of 4 actions (corresponding to straight motion, turns of $15^\circ$ to $45^\circ$ followed by forward steps, and $60^\circ$ turns in place) and the chunk $\texttt{STOP}$, giving $|\mathcal{C}_t|\le 11$.

\paragraph{Likelihood scoring.}
As an autoregressive model, the policy assigns a likelihood to any response.
We therefore score each candidate $c\in\mathcal{C}_t$ by its log likelihood, as is standard for language models on multiple choice questions~\cite{DBLP:conf/nips/BrownMRSKDNSSAA20,DBLP:journals/tacl/JiangADN21}.
Let $y_1,\dots,y_m$ be the action tokens of $c$ followed by the end token of the response (\eg, \texttt{<|im\_end|>}), so that candidates of different lengths are all scored as complete responses; then
\begin{equation}
  \ell_t(c)=\sum_{k=1}^{m}\log\pi_\theta\big(y_k\mid h_t,\,y_{<k}\big),
  \label{eq:chunk_logprob}
\end{equation}
where $\pi_\theta(y_k\mid h_t,y_{<k})$ is the probability that the policy assigns to $y_k$ among all tokens of its vocabulary.
All candidates reuse the KV cache of $h_t$, and those are scored in one batched forward pass.
Besides $\ell_t(c)$, this forward pass yields a hidden state for every candidate.
We denote by $z_t^c\in\mathbb{R}^d$ the hidden state of layer $L$ at the last action token of $c$, which depends on both $h_t$ and $c$.

\subsection{Evaluating candidates}
\label{sec:evaluation}

The policy log likelihood $\ell_t(c)$ measures the policy's preference
for candidate $c$. To assess the expected navigation outcome of each
candidate, we use a Move Critic to estimate the total steps to success
for move chunks and a Stop Critic to predict the probability of success
for chunks ending in \texttt{STOP}.

\paragraph{Move Critic.}
For each move candidate $c$, the Move Critic estimates the total number
of actions needed to stop successfully if the agent chooses $c$.
Its Qwen3.5-0.8B language backbone~\cite{qwen3.5} processes the
navigation history and all candidates in one sequence. The history
includes the instruction, visual features from the policy's frozen
vision encoder, and recently executed actions.

A learnable \texttt{\textless state\textgreater} token follows the
history. During training, an auxiliary head uses its output to predict
the direction of the goal relative to the agent. Each candidate then
appears as its actions in words, its policy hidden state $z_t^c$
projected through an MLP, and a learnable
\texttt{\textless score\textgreater} token. This final token gives
each candidate its own scoring position. A shared linear head maps
its output to the predicted step count $\hat d_t(c)$ for each move.
We shuffle the candidate order during training.

For each move candidate $c$, the oracle target $d_t^\ast(c)$ is the
chunk length $|c|$ plus the estimated number of additional actions
needed to stop successfully from its end pose.
At a given decision step $t$, let $\mathcal{M}_t$ denote the set of valid move
candidates. The Move Critic loss is
\begin{equation}
  \begin{aligned}
    \mathcal{L}_{\mathrm{MC},t}
    ={}& \sum_{c\in\mathcal{M}_t} \Bigg[
      -p_t^\ast(c)\log \hat p_t(c) \\
    &\qquad + \frac{H\bigl(\hat d_t(c)-d_t^\ast(c)\bigr)}
                    {|\mathcal{M}_t|}
    \Bigg] + \mathcal{L}_{\mathrm{goal},t}.
  \end{aligned}
  \label{eq:critic_loss}
\end{equation}
The first term is the cross entropy between the oracle distribution
$p^*_t=\operatorname{softmax}(-d_t^\ast(c)/\tau)$
and the predicted distribution
$\hat p_t=\operatorname{softmax}(-\hat d_t(c)/\tau)$.
The temperature $\tau$ controls how concentrated these distributions are.
The critic can match the oracle distribution even if it overestimates every candidate's action count by the same offset.
The second term uses smooth L1 loss $H$ to penalize the difference between
the predicted and target numbers of steps for each move candidate.
The final term $\mathcal{L}_{\mathrm{goal},t}$ is the cross entropy loss
for the auxiliary head.

\paragraph{Stop Critic.}
Executing \texttt{STOP} ends the episode, so we evaluate stopping separately.
For each candidate $c$ ending in \texttt{STOP}, the Stop Critic uses its
policy hidden state $z_t^c$ to predict the probability of a successful
stop, denoted by $\hat g_t(c)$.
We standardize this hidden state and pass it through an MLP with one hidden
layer and a GELU activation.
We train the MLP offline on stopping candidates collected during policy
rollouts. The oracle label $g_t^\ast(c)$ is 1 if the candidate would stop
within the success radius of the goal and 0 otherwise. We minimize
binary cross entropy between $\hat g_t(c)$ and $g_t^\ast(c)$.

\subsection{Bounded arbitration}
\label{sec:arbitration}
The frozen policy and the critics provide different signals about each
candidate. The policy likelihood measures how strongly the policy prefers
the candidate, while the critics estimate the outcome of executing it.
Since these estimates can be wrong, we use the policy log likelihood as
the base score and bound how much the critics can change it.

\paragraph{Candidate costs.}
We convert the two critic outputs from \cref{sec:evaluation} into a
common cost, with lower values indicating better candidates:
\begin{equation}
  \hat q_t(c)=
  \begin{cases}
    \hat d_t(c),
      & \text{if } \texttt{STOP}\notin c,\\
    |c|-1,
      & \text{if } \texttt{STOP}\in c
        \text{ and } \hat g_t(c)\geq 0.5,\\
    C_{\mathrm{fail}},
      & \text{if } \texttt{STOP}\in c
        \text{ and } \hat g_t(c)<0.5.
  \end{cases}
  \label{eq:candidate_cost}
\end{equation}
For a move chunk, $\hat d_t(c)$ already includes the actions in $c$.
For a chunk predicted to stop successfully, $|c|-1$ counts the actions
before \texttt{STOP}. A chunk predicted to stop unsuccessfully receives
a failure cost of $C_{\mathrm{fail}}=1000$.

\paragraph{Bounded scoring.}
We normalize the policy likelihoods over the candidate set $\mathcal{C}_t$ to obtain the policy prior
\begin{equation}
  p_t(c)=\frac{\exp\bigl(\ell_t(c)\bigr)}{\sum_{c'\in\mathcal{C}_t}\exp\bigl(\ell_t(c')\bigr)},
  \label{eq:policy_prior}
\end{equation}
which expresses the relative confidence of the language model among the candidates~\cite{DBLP:journals/tacl/JiangADN21}.
We define the advantage of $c$ as the expected cost under this prior minus the predicted cost of $c$,
\begin{equation}
  A_t(c)=\sum_{c'\in\mathcal{C}_t}p_t(c')\,\hat q_t(c')-\hat q_t(c).
  \label{eq:candidate_advantage}
\end{equation}
The adjusted score of each candidate is
\begin{equation}
  S_t(c)=\ell_t(c)+\alpha\tanh\!\left(\frac{A_t(c)}{\tau}\right),
  \label{eq:bounded_arbitration}
\end{equation}
where $\alpha>0$ sets the maximum correction magnitude and $\tau$ is the temperature used in \cref{eq:critic_loss}.
For small $|A_t(c)|$, the score correction is approximately
$\alpha A_t(c)/\tau$.
As $|A_t(c)|$ grows, the correction magnitude approaches its upper bound $\alpha$.
Setting $\alpha=0$ selects the most likely candidate under the frozen policy.

\paragraph{Two-stage arbitration.}
When the Stop Critic predicts that stopping will fail, it assigns the \texttt{STOP} candidate a cost of $C_{\mathrm{fail}}$.
Even a small prior probability for this candidate can raise the expected cost in \cref{eq:candidate_advantage} far above the cost of every move chunk.
All move candidates then receive nearly the same correction of $+\alpha$, leaving their ranking largely determined by the policy likelihood.
We therefore apply \cref{eq:bounded_arbitration} in two stages.
In the first stage, we score all candidates in $\mathcal{C}_t$ and execute the chunk with the highest score if it ends in \texttt{STOP}.
Otherwise, we renormalize $p_t$ over the move candidates and apply the same rule to select a move chunk.
This ensures that only move costs contribute to the advantages of the second stage.

\paragraph{Margin-quantile calibration.}
Different policies assign different priors to their candidate chunks.
We therefore set the adjustment bound $\alpha$ separately for each
policy using the gaps between its candidate scores.
Let $c_t^{(1)}$ and $c_t^{(2)}$ be the two candidates with the highest
policy log likelihoods in descending order, and let $\Delta_t$ denote the margin of $c_t^{(1)}$ over $c_t^{(2)}$:
\begin{equation}
  \Delta_t = \ell_t(c_t^{(1)}) - \ell_t(c_t^{(2)}).
  \label{eq:policy_margin}
\end{equation}

In either stage of arbitration, each candidate's score can change by
at most $\alpha$, so the gap between two candidates can shrink by at
most $2\alpha$. The critics can therefore overturn $c_t^{(1)}$ only
when $\Delta_t \leq 2\alpha$. We calibrate this threshold using
the margins observed on each policy's training rollouts and set
\begin{equation}
  \alpha = \tfrac{1}{2} Q_\rho(\Delta_t),
  \label{eq:margin_calibration}
\end{equation}
where $Q_\rho(\Delta_t)$ is the empirical $\rho$-quantile of the
observed margins. We use the same $\rho$ across policies and obtain
each policy's bound from its own margins without additional labels
or separate tuning. We study the effect of $\rho$ in \cref{fig:rho}.
\section{Experiments}
\subsection{Experimental setup}
\label{sec:setup}
\paragraph{Benchmarks and metrics.}
We evaluate on R2R-CE~\cite{DBLP:conf/cvpr/AndersonWTB0S0G18,DBLP:conf/eccv/KrantzWMBL20} and RxR-CE~\cite{DBLP:conf/emnlp/KuAPIB20} in the Habitat simulator~\cite{DBLP:conf/iccv/SavvaMPBKMZWJSL19} with Matterport3D scenes~\cite{DBLP:conf/3dim/ChangDFHNSSZZ17}, and report all results on the R2R-CE and RxR-CE val-unseen splits.
R2R-CE val-unseen has 1,839 episodes; on RxR-CE we use only the English instructions, which gives 3,669 episodes.
The agent observes only monocular RGB images and has four actions: move forward, turn left or right, and stop.
We report navigation error (NE), oracle success rate (OS), success rate (SR), and success weighted by path length (SPL), and additionally normalized dynamic time warping (nDTW) on RxR-CE.

\paragraph{Training data.}
We roll out each frozen policy on the same 7,705 training episodes.
These comprise one quarter of the R2R-CE training episodes~\cite{DBLP:conf/cvpr/AndersonWTB0S0G18,DBLP:conf/eccv/KrantzWMBL20}
and one quarter of the English RxR-CE training episodes~\cite{DBLP:conf/emnlp/KuAPIB20,DBLP:conf/eccv/KrantzWMBL20}.
At each decision step, we replace the policy's proposed chunk $c_t^\pi$
with a random move chunk with probability 0.2 to cover off-route states
that may arise from test-time interventions.
An oracle simulates every candidate from the current pose on Habitat's
navigation mesh. For a move chunk, it estimates the remaining steps
from the chunk's end pose using the geodesic distance to the goal
and the turn needed to face the shortest path. Adding the chunk length
gives the training target. For a chunk ending in \texttt{STOP}, the
oracle checks whether the stopping position lies within the success
radius. We also use the goal direction relative to the agent's current heading
to supervise the Move Critic through its auxiliary loss
$\mathcal{L}_{\mathrm{goal}}$.

\paragraph{Implementation details.}
We use the official checkpoints for StreamVLN~\cite{DBLP:conf/icra/WeiWYWMZCWCLP26},
Uni-NaVid~\cite{ZhangJ-RSS-25} and CorrectNav~\cite{DBLP:conf/aaai/YuLYZFZD26}.
For each frozen policy, we train a separate Move Critic and Stop Critic
on its own rollouts. The Move Critic training sets range from
approximately 230,000 to 440,000 decision steps.

We use the same temperature $\tau=4$ for all three policies.
We set the shared quantile to $\rho^*=0.8$ in early experiments with StreamVLN and reuse it unchanged for Uni-NaVid and CorrectNav.
StreamVLN stores previous action responses in its KV cache. When
arbitration changes its proposed chunk, we update the cache with the
response tokens of the executed chunk so that the history reflects
the actions actually taken. Uni-NaVid and CorrectNav omit previous
action responses from their prompts and therefore require no such
update. Further implementation details are provided in the
supplementary material.

\begin{figure*}[t]
  \centering
  \includegraphics[width=\textwidth]{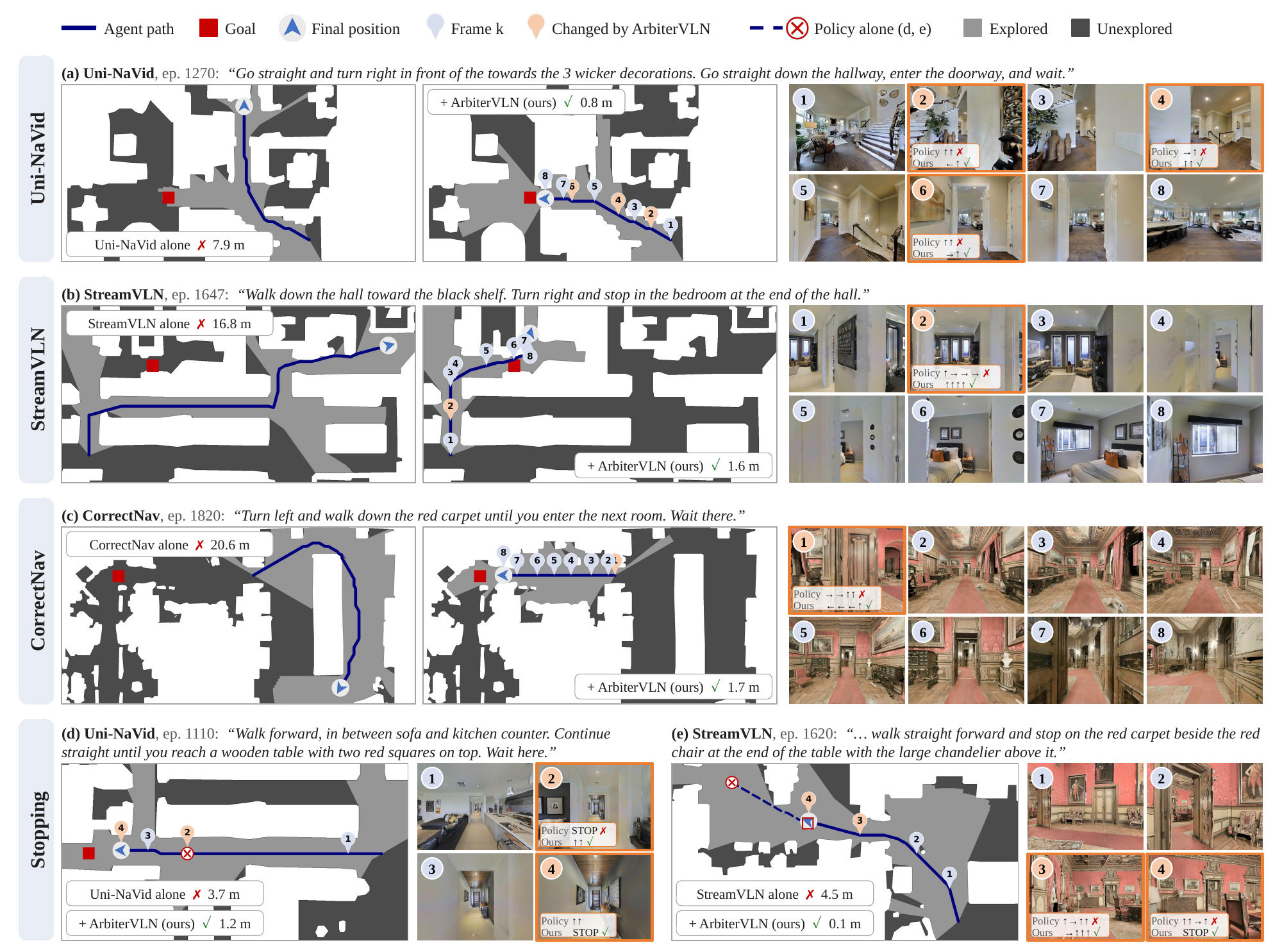}
    \caption{\textbf{Qualitative results on R2R-CE val-unseen.}
      (a)--(c): the policy alone takes a wrong route; each row shows the top-down maps of the policy alone and of ArbiterVLN, and egocentric frames of the ArbiterVLN run taken at the numbered pins.
      (d), (e): the policy alone stops at the wrong place.
      An orange frame marks a step at which ArbiterVLN executed a chunk other than the policy's proposal; its inset compares the two chunks ($\uparrow$ forward, $\leftarrow$/$\rightarrow$ turn).
      Map labels give the final distance to the goal, and a run succeeds within 3\,m.}
  \label{fig:qual}
\end{figure*}

\subsection{Main results}
\label{sec:main_results}

\Cref{tab:sota} compares ArbiterVLN with existing methods on R2R-CE and RxR-CE.
With all three base policies frozen, ArbiterVLN improves both SR and SPL in all six evaluations.
On R2R-CE, SR rises from 56.82\% to 61.17\% for StreamVLN, from 65.36\% to 67.97\% for CorrectNav, and from 52.83\% to 55.23\% for Uni-NaVid.
On the English split of RxR-CE, the corresponding gains are 3.54, 3.08, and 1.94 percentage points.
NE decreases in five of the six settings.
The only exception is Uni-NaVid on R2R-CE, where NE increases slightly from 5.09\,m to 5.13\,m.

On RxR-CE, nDTW decreases for StreamVLN and CorrectNav, even as both policies reach the goal more often.
This pattern is consistent with the Move Critic's training objective, which measures the estimated number of actions needed to stop successfully.
The objective does not directly reward adherence to the reference path.

On R2R-CE, CorrectNav with ArbiterVLN achieves the highest SPL (63.8) among the methods in \cref{tab:sota}.
Its SR of 68.0\% ranks second only to LightNav-0~\cite{wang2026lightnav0elicitingvlmspatial} at 68.5\%.
Unlike these methods, ArbiterVLN does not train the navigation policy.
It keeps the base policy frozen and only arbitrates among candidate chunks at test time.

\begin{table*}[t]
  \caption{Comparison with state-of-the-art methods on the val-unseen splits of R2R-CE and RxR-CE.
    Pano., Odo.\ and D.\ denote panoramic view, odometry and depth, and S.RGB denotes monocular RGB.
    $^\dagger$Reproduced with the officially released weights under our evaluation setting.
    Bold numbers mark where ArbiterVLN improves over the same policy.}
  \label{tab:sota}
  \centering
  \small
  \setlength{\tabcolsep}{4.5pt}
  \begin{tabular}{lcccccccccccc}
    \toprule
    & \multicolumn{4}{c}{Observation} & \multicolumn{4}{c}{R2R-CE Val-Unseen} & \multicolumn{4}{c}{RxR-CE Val-Unseen} \\
    \cmidrule(lr){2-5} \cmidrule(lr){6-9} \cmidrule(lr){10-13}
    Method & Pano. & Odo. & D. & S.RGB & NE$\downarrow$ & OS$\uparrow$ & SR$\uparrow$ & SPL$\uparrow$ & NE$\downarrow$ & SR$\uparrow$ & SPL$\uparrow$ & nDTW$\uparrow$ \\
    \midrule
    CMA~\cite{DBLP:conf/cvpr/HongWWG22}               & \checkmark & \checkmark & \checkmark &            & 6.20 & 52.0 & 41.0 & 36.0 & 8.76  & 26.5 & 22.1 & 47.0 \\
    Sim2Sim~\cite{DBLP:conf/eccv/KrantzL22}              & \checkmark & \checkmark & \checkmark &            & 6.07 & 52.0 & 43.0 & 36.0 & --    & --   & --   & --   \\
    DreamWalker~\cite{DBLP:conf/iccv/WangLGW23}    & \checkmark & \checkmark & \checkmark &            & 5.53 & 59.0 & 49.0 & 44.0 & --    & --   & --   & --   \\
    GridMM~\cite{DBLP:conf/iccv/Wang0YLJ23}              & \checkmark & \checkmark & \checkmark &            & 5.11 & 61.0 & 49.0 & 41.0 & --    & --   & --   & --   \\
    ScaleVLN~\cite{DBLP:conf/iccv/WangLHWWBG0Q23}           & \checkmark & \checkmark & \checkmark &            & 4.80 & --   & 55.0 & 51.0 & --    & --   & --   & --   \\
    ETPNav~\cite{DBLP:journals/pami/AnWWWHHW25}                & \checkmark & \checkmark & \checkmark &            & 4.71 & 65.0 & 57.0 & 49.0 & 5.64  & 54.7 & 44.8 & 61.9 \\
    \midrule
    LAW~\cite{DBLP:conf/emnlp/RaychaudhuriWPJ21}       &            & \checkmark & \checkmark & \checkmark & 6.83 & 44.0 & 35.0 & 31.0 & 10.90 & 8.0  & 8.0  & 38.0 \\
    CM2~\cite{DBLP:conf/cvpr/GeorgakisSWDMRD22}             &            & \checkmark & \checkmark & \checkmark & 7.02 & 41.5 & 34.3 & 27.6 & --    & --   & --   & --   \\
    Sim2Real~\cite{DBLP:conf/corl/WangLYLJ24}               &            & \checkmark & \checkmark & \checkmark & 5.95 & 55.8 & 44.9 & 30.4 & 8.79  & 25.5 & 18.1 & --   \\
    Seq2Seq~\cite{DBLP:conf/eccv/KrantzWMBL20}           &            &            & \checkmark & \checkmark & 7.77 & 37.0 & 25.0 & 22.0 & 12.10 & 13.9 & 11.9 & 30.8 \\
    CMA~\cite{DBLP:conf/eccv/KrantzWMBL20}               &            &            & \checkmark & \checkmark & 7.37 & 40.0 & 32.0 & 30.0 & --    & --   & --   & --   \\
    NavMorph~\cite{DBLP:conf/iccv/YaoGX25}           &            &            & \checkmark & \checkmark & 5.75 & 56.9 & 47.9 & 33.2 & 8.85  & 30.8 & 22.8 & 44.2 \\
    \midrule
    NaVid~\cite{DBLP:conf/rss/ZhangWXZHF0ZW24}               &            &            &            & \checkmark & 5.47 & 49.1 & 37.4 & 35.9 & --    & --   & --   & --   \\
    MapNav~\cite{DBLP:conf/acl/ZhangHXZZWZWZX25}             &            &            &            & \checkmark & 4.93 & 53.0 & 39.7 & 37.2 & --    & --   & --   & --   \\
    NaVILA~\cite{ChengA-RSS-25}             &            &            &            & \checkmark & 5.22 & 62.5 & 54.0 & 49.0 & 6.77  & 49.3 & 44.0 & 58.8 \\
    JanusVLN~\cite{DBLP:conf/iclr/ZengQCXXWLXW26}          &            &            &            & \checkmark & 4.78 & 65.2 & 60.5 & 56.8 & 6.06  & 56.2 & 47.5 & 62.1 \\
    DualVLN~\cite{DBLP:conf/iclr/WeiWPYYFCZWPL26}       &            &            &            & \checkmark & 4.05 & 70.7 & 64.3 & 58.5 & 4.58  & 61.4 & 51.8 & 70.0 \\
    Qwen-RobotNav-4B~\cite{zhang2026qwenrobotnavtechnicalreportscalable} &        &            &            & \checkmark & 4.22 & 73.6 & 66.9 & 60.5 & 4.15  & 71.3 & 61.5 & 68.6 \\
    Qwen-RobotNav-8B~\cite{zhang2026qwenrobotnavtechnicalreportscalable} &        &            &            & \checkmark & 4.36 & 72.7 & 65.7 & 59.6 & 4.16  & 73.4 & 63.5 & 69.9 \\
    LightNav-0~\cite{wang2026lightnav0elicitingvlmspatial}        &            &            &            & \checkmark & 3.91 & 73.7 & 68.5 & 62.8 & 3.66  & 73.6 & 64.5 & 67.4 \\
    \midrule
    \textbf{Uni-NaVid}$^\dagger$~\cite{ZhangJ-RSS-25} & & & & \checkmark & 5.09 & 57.5 & 52.8 & 48.6 & 5.91 & 56.1 & 44.5 & 61.1 \\
    \rowcolor{gray!15}
    \textbf{Uni-NaVid + ArbiterVLN}    &            &            &            & \checkmark & 5.13 & \textbf{61.4} & \textbf{55.2} & \textbf{50.4} & \textbf{5.70} & \textbf{58.0} & \textbf{46.9} & \textbf{61.9} \\
    \midrule
    \textbf{StreamVLN}$^\dagger$~\cite{DBLP:conf/icra/WeiWYWMZCWCLP26} & & & & \checkmark & 4.92 & 64.1 & 56.8 & 50.6 & 5.59 & 54.6 & 45.8 & 63.9 \\
    \rowcolor{gray!15}
    \textbf{StreamVLN + ArbiterVLN}    &            &            &            & \checkmark & \textbf{4.44} & \textbf{70.2} & \textbf{61.2} & \textbf{53.8} & \textbf{5.05} & \textbf{58.1} & \textbf{47.7} & 62.3 \\
    \midrule
    \textbf{CorrectNav}$^\dagger$~\cite{DBLP:conf/aaai/YuLYZFZD26} & & & & \checkmark & 4.28 & 68.5 & 65.4 & 62.3 & 4.10 & 69.8 & 62.3 & 73.6 \\
    \rowcolor{gray!15}
    \textbf{CorrectNav + ArbiterVLN}   &            &            &            & \checkmark & \textbf{4.07} & \textbf{71.8} & \textbf{68.0} & \textbf{63.8} & \textbf{3.89} & \textbf{72.9} & \textbf{64.1} & 72.8 \\
    \bottomrule
  \end{tabular}
\end{table*}

\paragraph{Qualitative results.}
\Cref{fig:qual} shows five R2R-CE episodes in which the policy alone fails and ArbiterVLN succeeds.
In (a)--(c), the policy takes a wrong turn early and does not recover.
In (a), Uni-NaVid walks up the wrong hallway.
In (b), StreamVLN turns into the long hallway too early.
In (c), CorrectNav turns right although the instruction begins with ``Turn left''.
They stop 7.9\,m, 16.8\,m and 20.6\,m from the goal.
In (d) and (e), the policy follows the route but stops at the wrong place.
In (d), Uni-NaVid stops 3.7\,m before the goal, while ArbiterVLN rejects this stop and continues toward the table.
In (e), StreamVLN walks past the goal and stops 4.5\,m away, while ArbiterVLN stops next to the goal.
In each of these episodes, ArbiterVLN replaces only one to three of the policy's proposals.
At all other decisions, it executes the policy's own proposal.
These few changes bring the agent to within 0.8\,m, 1.6\,m, 1.7\,m, 1.2\,m and 0.1\,m of the goal.

\begin{figure*}[t]
  \centering
  \begin{minipage}[b]{0.49\textwidth}
    \centering
    \includegraphics[width=\linewidth]{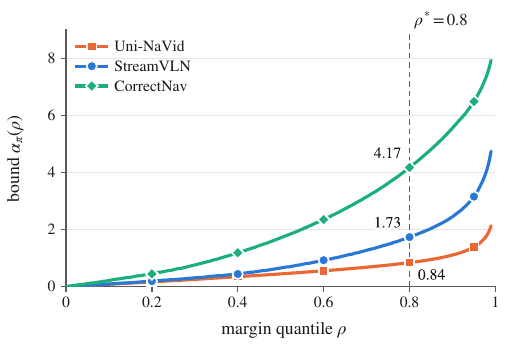}
  \end{minipage}\hfill
  \begin{minipage}[b]{0.49\textwidth}
    \centering
    \includegraphics[width=\linewidth]{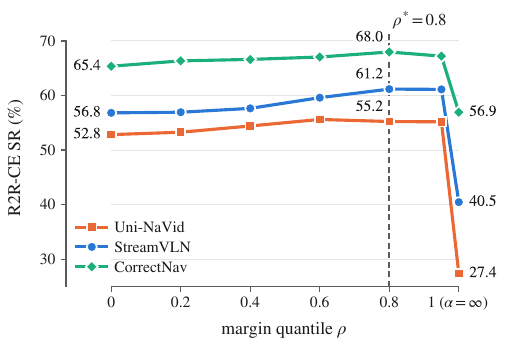}
  \end{minipage}
    \caption{\textbf{Calibrating the arbitration bound and its effect on navigation success.}
      \textbf{Left.} For each policy $\pi$, the bound $\alpha_\pi(\rho)$
      is half the $\rho$-quantile of the gap between the two highest
      candidate log-likelihoods on its training rollouts. The labels show
      each policy's bound at the shared quantile $\rho^*=0.8$.
      \textbf{Right.} Success rate on R2R-CE val-unseen. The points at
      $\rho=0$ show the original policies, and the rightmost points show
      the results with the bound removed ($\alpha=\infty$).
      All three policies improve over their baselines at $\rho^*=0.8$
      and fall below them when the bound is removed.}
  \label{fig:rho}
\end{figure*}

\paragraph{Robot deployment and inference latency.}
We perform real-world experiments on a Clearpath Jackal wheeled robot equipped with a ZED~2 camera for RGB observations.
We deploy StreamVLN together with the Move Critic and the Stop Critic on a remote workstation with two NVIDIA RTX 3090 GPUs.
The robot sends its current RGB frame to the server after each action.
The server runs inference and returns executable action commands to the robot.
The average inference latency is 0.59\,s for 4 actions, compared with 0.38\,s for StreamVLN alone.
Of the added 0.21\,s, the Move Critic and the Stop Critic take 0.11\,s.
The rest is mainly the policy scoring the candidates (0.09\,s).

\subsection{Ablation study}
\paragraph{Critic ablations.}
We evaluate the contributions of the Move Critic and the Stop Critic
on R2R-CE val-unseen using StreamVLN as the base policy.
When either critic is removed, the frozen policy handles the
corresponding decision. All arbitration variants use the same
calibrated bound $\alpha=1.73$.
As shown in \cref{tab:ablation}, the Move Critic alone raises SR
from 56.82\% to 58.35\%, while the Stop Critic alone raises it to
57.59\%. Together, the two critics achieve the best results on all
four metrics. Their combined SR gain of 4.35 percentage points is
nearly twice the sum of their individual gains.

The stopping decisions help explain why the two critics work well
together. Most of the stops rejected by the Stop Critic alone would have failed. 
Adding the Move Critic to the Stop Critic raises the fraction of
episodes in which StreamVLN reaches the success radius from 65.91\%
to 70.20\%. With more opportunities to stop near the goal, the number
of successful stops initiated by the Stop Critic rises from 169 to 209 on R2R-CE val-unseen split.

We also test whether the Move Critic benefits from the frozen policy's representation of each candidate.
With both critics enabled, removing $z_t^c$ from the Move Critic's inputs lowers SR from 61.17\% to 59.27\%. This drop suggests that the policy's representation of each move provides useful information beyond what the critic can infer from the navigation history and action text alone.
Even without this input, ArbiterVLN still outperforms the frozen policy on all four metrics.

\begin{table}[t]
  \centering
  \caption{Critic ablations for StreamVLN on R2R-CE val-unseen.
    Move and Stop indicate which critics are enabled. The $z_t^c$ column indicates whether the Move Critic receives the policy hidden state for each candidate. All arbitration variants use $\alpha=1.73$.}
  \label{tab:ablation}
  \begin{tabular}{@{}ccccccc@{}}
    \toprule
    Move & Stop & $z_t^c$ & NE$\downarrow$ & OS$\uparrow$
         & SR$\uparrow$ & SPL$\uparrow$ \\
    \midrule
               &            &            & 4.92 & 64.11 & 56.82 & 50.56 \\
               & \checkmark &            & 5.01 & 65.91 & 57.59 & 50.73 \\
    \checkmark &            & \checkmark & 4.50 & 66.61 & 58.35 & 52.06 \\
    \checkmark & \checkmark &            & 4.69 & 68.19 & 59.27 & 51.84 \\
    \checkmark & \checkmark & \checkmark & \textbf{4.44} & \textbf{70.20}
                                         & \textbf{61.17} & \textbf{53.82} \\
    \bottomrule
  \end{tabular}
\end{table}

\paragraph{One quantile across policies.}
The same quantile corresponds to different score margins across policies
(\cref{fig:rho}, left). At $\rho^*=0.8$, the calibrated bound is
$0.84$ for Uni-NaVid, $1.73$ for StreamVLN, and $4.17$ for CorrectNav. At this percentile, the three policies show a clear pattern: those with higher baseline SR on R2R-CE favor their top candidate more strongly.
The quantile determines which policy choices the critics can overturn.
Whether they actually do so depends on how they score the alternatives.
On R2R-CE val-unseen, the gap between the two highest policy scores
falls below the calibrated threshold in 68--85\% of decisions across
the three policies. Yet the executed chunk differs from the policy's
top choice in only 10.1--11.9\% of decisions. Thus, a shared training
quantile yields similar intervention rates.

\paragraph{Effect of the bound.}
We vary $\alpha$ while keeping the other settings fixed
(\cref{fig:rho}, right). At $\rho^*=0.8$, all three policies improve
over their respective baselines. Increasing $\rho$ to $0.95$ raises
the intervention rate for every policy by 4.8--8.2 percentage points,
yet none gains further in SR. Uni-NaVid reaches its highest
observed SR at $\rho=0.6$. Removing the bound ($\alpha=\infty$) lets the critics dominate candidate selection and overturn the policy's top choice in 65--67\% of decisions. SR then falls below the original policy by
16.4 points for StreamVLN, 8.4 for CorrectNav, and 25.4 for Uni-NaVid.

\paragraph{Which episodes change outcome?}
We compare outcomes with and without arbitration on the same episodes
of R2R-CE val-unseen. At $\rho=0.8$, StreamVLN recovers 256 baseline
failures but loses 176 baseline successes. At $\rho=0.95$, it recovers
267 and loses 188. The extra 11 recoveries and 12 losses nearly cancel,
explaining why SR changes little despite more frequent interventions.
Without the bound, StreamVLN still recovers 200 failures but loses
501 successes. For CorrectNav, removing the bound raises recoveries
from 150 to 153 but triples losses from 102 to 308. The bound helps
preserve episodes the frozen policy would already solve.

\section{Conclusion}
\label{sec:conclusion}
We presented ArbiterVLN for correcting the decisions of a frozen VLN
policy before execution. 
For each candidate move chunk, the Move Critic estimates how many actions the agent would need in total to reach the goal and stop.
The Stop Critic estimates whether a stopping candidate would succeed.
ArbiterVLN uses these estimates to decide whether to stop and which
move to execute if navigation continues. 
It bounds the change to each candidate's score so that a sufficiently strong policy preference is preserved. 
We calibrate this bound from each policy's score margins without additional labels. 
The same quantile chosen on StreamVLN can transfer to Uni-NaVid and CorrectNav.

Using rollouts from only a quarter of the training episodes in each
benchmark, ArbiterVLN improves success rates by 1.9--4.4 percentage
points across all three policies on R2R-CE and RxR-CE. 
Removing the bound lowers success below all three original policies on R2R-CE,
showing the value of retaining the policy's own preferences during arbitration. 
The bound also limits which errors ArbiterVLN can correct.
If the policy scores a premature \texttt{STOP} more than twice the
adjustment bound above every move candidate, even a correct prediction
from the Stop Critic cannot prevent the episode from ending.
Applying ArbiterVLN to a new policy also requires access to its hidden
states and candidate log-likelihoods to train and use a separate pair
of critics.
\section*{LLM Usage Statement}

OpenAI ChatGPT was used for language polishing
and grammatical corrections throughout the manuscript. 
We used Claude Code (Anthropic) to help debug the experiment code.
All scientific content, methodological designs,
experimental results, and conclusions were developed
and verified by the authors.

{
    \small
    \bibliographystyle{ieeenat_fullname}
    \bibliography{main}
}

\appendix
\renewcommand{\thesection}{\Alph{section}}
\renewcommand{\thetable}{S\arabic{table}}
\renewcommand{\thefigure}{S\arabic{figure}}
\renewcommand{\theequation}{S\arabic{equation}}
\setcounter{table}{0}
\setcounter{figure}{0}
\setcounter{equation}{0}
\clearpage
\maketitlesupplementary

\section{Policies and evaluation settings}
\label{sec:supp_policy}

We keep all three policies frozen and use their official implementations
for prompting, visual input, and action parsing.
\Cref{tab:supp_policy_settings} lists the evaluation settings, candidate
scoring procedures, and extraction layers for $z_t^c$.

CorrectNav uses the same fixed library $\mathcal{L}$ as StreamVLN
(\cref{tab:supp_policy_settings}).
The official Uni-NaVid agent executes only the first two generated actions.
For Uni-NaVid, we therefore enumerate all thirteen prefixes of at most
two actions (\cref{tab:supp_policy_settings}), so its sampled
proposal is always one of the candidates.

StreamVLN and CorrectNav produce their proposals $c_t^\pi$ by selecting
the most likely token at each step, whereas Uni-NaVid samples its tokens.
The proposal can therefore differ from the candidate with the highest
sequence likelihood.
The intervention rate is the fraction of policy
calls at which the executed chunk differs from this most likely candidate.

\begin{table*}[t]
  \centering
  \caption{
    \textbf{Policy implementations, evaluation settings, and training data.}
    The hidden state $z_t^c$ is extracted at the last action token
    of the candidate scoring sequence.
    Here and in all figures, $\uparrow$ moves 0.25\,m forward,
    $\leftarrow$ and $\rightarrow$ turn by the angle given here,
    and \texttt{STOP} ends the episode; a Uni-NaVid prefix ends at
    its first \texttt{STOP}.
    A Move Critic sample is one policy call, and a Stop Critic sample
    is one candidate ending in \texttt{STOP}.
  }
  \label{tab:supp_policy_settings}
  \small
  \setlength{\tabcolsep}{4pt}
  \renewcommand{\arraystretch}{1.2}
  \begin{tabular}{
    @{}
    >{\raggedright\arraybackslash}p{0.19\textwidth}
    >{\raggedright\arraybackslash}p{0.25\textwidth}
    >{\raggedright\arraybackslash}p{0.25\textwidth}
    >{\raggedright\arraybackslash}p{0.25\textwidth}
    @{}
  }
    \toprule
    Setting & Uni-NaVid & StreamVLN & CorrectNav \\
    \midrule

    Checkpoint
    & \path{uninavid-7b-full-224-video-fps-1-grid-2}
    & \path{StreamVLN_Video_qwen_1_5_r2r_rxr_envdrop_scalevln_v1_3}
    & \path{checkpoint-1400} \\

    Language backbone\newline
    (layers / hidden size)
    & Vicuna-7B\newline (32 / 4096)
    & Qwen2-7B\newline (28 / 3584)
    & Qwen2-7B\newline (28 / 3584) \\

    Actions generated / executed per call
    & 4 / 2
    & 4 / 4
    & 6 / 4 \\

    Forward step / turn angle
    & 0.25\,m / $30^\circ$
    & 0.25\,m / $15^\circ$
    & 0.25\,m / $30^\circ$ \\

    Policy decoding
    & Sampling\newline
      temperature $0.2$,\newline
      top-$p$ $0.6$, top-$k$ $50$
    & Greedy
    & Greedy \\

    Candidates
    & 13 prefixes of up to two actions:\newline
      \texttt{STOP};\newline
      $\uparrow\,\texttt{STOP}$, $\uparrow\uparrow$,
      $\uparrow\leftarrow$, $\uparrow\rightarrow$;\newline
      $\leftarrow\,\texttt{STOP}$, $\leftarrow\uparrow$,
      $\leftarrow\leftarrow$, $\leftarrow\rightarrow$;\newline
      $\rightarrow\,\texttt{STOP}$, $\rightarrow\uparrow$,
      $\rightarrow\leftarrow$, $\rightarrow\rightarrow$
    & \multicolumn{2}{>{\raggedright\arraybackslash}p{\dimexpr0.50\textwidth+2\tabcolsep\relax}}{%
      Own chunk + 10 fixed, at most 11 after removing duplicates:\newline
      $\uparrow\uparrow\uparrow\uparrow$;
      $\leftarrow\uparrow\uparrow\uparrow$,
      $\rightarrow\uparrow\uparrow\uparrow$;
      $\leftarrow\leftarrow\uparrow\uparrow$,
      $\rightarrow\rightarrow\uparrow\uparrow$;\newline
      $\leftarrow\leftarrow\leftarrow\uparrow$,
      $\rightarrow\rightarrow\rightarrow\uparrow$;
      $\leftarrow\leftarrow\leftarrow\leftarrow$,
      $\rightarrow\rightarrow\rightarrow\rightarrow$;
      \texttt{STOP}} \\

    Tokens included in the likelihood
    & Action tokens of the reply prefix
    & Action tokens and the end token
      \texttt{\textless|im\_end|\textgreater}
    & The four actions after \texttt{Final Answer:},
      padded with \texttt{STOP} \\

    Extraction of $z_t^c$
    & Layer 16
    & Layer 24
    & Layer 24 \\

    Episode limit
    & 500 steps; official \texttt{STOP} after 400 (R2R-CE)
      or 500 (RxR-CE) steps, or after 25 steps without
      change in goal distance
    & 500 steps
    & 162 (R2R-CE) or 400 (RxR-CE) steps \\

    Changes to the official evaluation
    & None; the official split drops 3 R2R-CE episodes,
      so comparisons use 1,836
    & None
    & Correct RGB channel order instead of the official BGR swap;
      \texttt{bf16} instead of \texttt{fp16} \\

    \midrule

    R2R-CE training calls
    & 97,201 & 65,442 & 53,722 \\

    RxR-CE training calls
    & 342,507 & 184,841 & 174,624 \\

    Move Critic samples
    & 439,708 & 250,283 & 228,346 \\

    Stop Critic samples
    & 1,758,832 & 256,611 & 234,679 \\

    \bottomrule
  \end{tabular}
\end{table*}

\section{Training data and critic training}
\label{sec:supp_training}

\newsavebox{\supppromptbox}
\begin{lrbox}{\supppromptbox}
\begin{minipage}{0.97\textwidth}
\footnotesize
\begin{verbatim}
Instruction: Go down the hall towards the eye chart. Keep walking past it on your left, and a sitting
             area on your right. Stop when you get to a long dining table.
Memory views:[M1][M2][M3][M4][M5][M6][M7][M8]
Recent views:[W1][W2][W3][CUR]
Previous actions: forward forward forward forward forward left forward forward
<state>
Candidate: forward forward forward left[z]<score>
Candidate: forward forward forward forward[z]<score>
Candidate: left forward forward forward[z]<score>
Candidate: right forward forward forward[z]<score>
Candidate: left left forward forward[z]<score>
Candidate: right right forward forward[z]<score>
Candidate: left left left forward[z]<score>
Candidate: right right right forward[z]<score>
Candidate: left left left left[z]<score>
Candidate: right right right right[z]<score>
Candidate: stop[z]<score>
\end{verbatim}
\end{minipage}
\end{lrbox}

\begin{figure*}[t]
  \centering
  \fbox{\usebox{\supppromptbox}}
  \caption{
    \textbf{Move Critic input for one StreamVLN call}
    (R2R-CE val-unseen, episode 419, step 44).
    [M1]--[M8] are memory views and [W1]--[W3] are earlier views
    of the current window, each with $7\times7$ tokens;
    [CUR] is the current view with $14\times14$ tokens.
    [z] is the projected hidden state $z_t^c$ of the candidate,
    and the first candidate is the policy's own chunk.
  }
  \label{fig:supp_critic_prompt}
\end{figure*}

\paragraph{Training data.}
The 7,705 training episodes consist of one quarter of the R2R-CE
training episodes (2,705 of 10,819) and one quarter of the English
RxR-CE training episodes (5,000 of 19,996).
They cover 60 training scenes.
At each call, we record the likelihood, hidden state, and simulator
cost of every candidate (\cref{tab:supp_policy_settings}).

\begin{table*}[t]
  \centering
  \caption{
    \textbf{Critic architectures and training settings.}
    $d_t^\ast$ is the simulator cost of \cref{eq:supp_move_cost}
    and $\hat d_t$ the predicted step count, as in Eq.~(2)
    of the main paper.
  }
  \label{tab:supp_critic_settings}
  \small
  \setlength{\tabcolsep}{4pt}
  \renewcommand{\arraystretch}{1.2}
  \begin{tabular}{
    @{}
    >{\raggedright\arraybackslash}p{0.13\textwidth}
    >{\raggedright\arraybackslash}p{0.57\textwidth}
    >{\raggedright\arraybackslash}p{0.26\textwidth}
    @{}
  }
    \toprule
    & Move Critic & Stop Critic \\
    \midrule

    Input
    & The sequence in \cref{fig:supp_critic_prompt}
    & Standardized $z_t^c$ of a candidate ending in \texttt{STOP} \\

    Network
    & Language backbone of Qwen3.5-0.8B
      (24 layers, 498M parameters, all trained);
      two-layer MLP projections (LayerNorm, Linear, GELU, Linear)
      for visual features and $z_t^c$, rescaled to the embedding
      magnitude; 17 learnable view-slot embeddings;
      7.0M new parameters (7.8M for Uni-NaVid)
    & MLP $d\to512\to1$ with GELU and dropout 0.1, then sigmoid \\

    Visual tokens
    & StreamVLN, CorrectNav: 1152-d SigLIP,
      $7\times7$ per past frame and $14\times14$ for the current
      view; Uni-NaVid: 1408-d EVA-ViT-G, $8\times8$ per view
    & --- \\

    Losses
    & Eq.~(2) of the main paper with $\tau=4$; the smooth L1 term
      is applied to $(\hat d_t-d_t^\ast)/10$ with $\beta=0.5$
    & Binary cross entropy \\

    Candidate order
    & Shuffled in training; forward and reverse orders averaged
      at test time
    & --- \\

    Optimization
    & AdamW ($\beta=(0.9,0.95)$, weight decay 0.05,
      clipping 1.0, \texttt{bf16});
      learning rate $2\times10^{-5}$ (backbone) and
      $3\times10^{-4}$ (new modules);
      200 warm-up steps for new modules with the backbone frozen,
      then 200 for the backbone; cosine decay
    & AdamW, learning rate $10^{-3}$, weight decay $10^{-2}$ \\

    Schedule
    & 3 epochs, batch 32, seed 1234
    & 2 epochs, batch 512 \\

    \bottomrule
  \end{tabular}
\end{table*}

\paragraph{Labels.}
A move candidate $c$ is executed on the navigation mesh with sliding,
so a candidate that runs into a wall is evaluated at the pose where
it actually ends.
At this pose, let $d$ be the geodesic distance to the goal and
$\Delta\theta$ the angle between the heading of the agent and
the direction of the shortest path.
We estimate the remaining actions in the target $d_t^\ast(c)$
(Eq.~(2) of the main paper) as the forward steps needed to come
0.5\,m inside the success radius, the turns needed to face the shortest
path, and one \texttt{STOP}:
\begin{equation}
  d_t^\ast(c) = |c| + s,
  \qquad
  s = \left\lceil
        \frac{d-2.5\,\mathrm{m}}{0.25\,\mathrm{m}}
      \right\rceil
      + \operatorname{round}\!\left(
          \frac{\Delta\theta}{\theta_{\mathrm{turn}}}
        \right) + 1,
  \label{eq:supp_move_cost}
\end{equation}
where $s=1$ if $d\le2.5$\,m and $\theta_{\mathrm{turn}}$ is
the turn angle of the policy.
We refer to $d_t^\ast(c)$ as the simulator cost of $c$.
Candidates from which the goal is unreachable receive a cost
of 1000 and are excluded from the loss.
For the auxiliary task, the goal direction relative to the agent
is discretized into 24 bins of $15^\circ$.
The soft target assigns 0.7 to the correct bin and 0.15 to each neighbor.

\paragraph{Critics.}
\Cref{tab:supp_critic_settings} lists the architectures and training
settings of the two critics, and \cref{fig:supp_critic_prompt} shows
the complete Move Critic input for one StreamVLN call.
Both critics read $z_t^c$ from the policy layer given in
\cref{tab:supp_policy_settings}.

\paragraph{Move Critic accuracy.}
To measure how well the Move Critic ranks candidates, we evaluate it
offline on every call recorded during the main ArbiterVLN runs on
R2R-CE val-unseen, using the simulator costs as ground truth
(\cref{tab:supp_critic_accuracy}).
For all three policies, the critic ranks moves better than the
likelihood of the policy on every aggregate metric.
Its top choice is a lowest-cost move in 48--59\% of calls.
ArbiterVLN therefore bounds the influence of the critic instead
of following its ranking directly (\cref{sec:supp_arbitration}).

\begin{table*}[t]
  \centering
  \caption{
    \textbf{Move Critic accuracy on states visited by ArbiterVLN
    on R2R-CE val-unseen.}
    A selection counts as correct for best-candidate accuracy
    if its simulator cost is the lowest among the valid moves.
    Regret is the simulator cost of the selected move minus
    the lowest cost and is measured in actions.
    Pairwise accuracy is the share of move pairs with different
    costs that are ordered correctly.
    The policy ranks moves by likelihood, and random selection
    is uniform over valid moves.
  }
  \label{tab:supp_critic_accuracy}
  \small
  \setlength{\tabcolsep}{7pt}
  \renewcommand{\arraystretch}{1.15}
  \begin{tabular}{@{}lccc@{}}
    \toprule
    & Uni-NaVid & StreamVLN & CorrectNav \\
    \midrule

    Policy calls
    & 64,506 & 45,953 & 28,839 \\

    Best-candidate accuracy: critic / policy
    & 59.0\% / 46.6\%
    & 48.4\% / 38.3\%
    & 57.7\% / 49.5\% \\

    Mean regret: critic / policy / random
    & 1.15 / 1.42 / 1.81
    & 2.49 / 3.02 / 3.87
    & 1.94 / 2.22 / 3.76 \\

    Pairwise ranking accuracy: critic / policy
    & 66.3\% / 55.9\%
    & 65.1\% / 57.4\%
    & 70.0\% / 57.6\% \\

    \midrule
    \multicolumn{4}{@{}l}{Pairwise ranking accuracy by cost difference:
      critic / policy} \\

    \quad 1--2
    & 65.9\% / 54.6\% & 59.8\% / 52.4\% & 63.7\% / 50.9\% \\
    \quad 3--5
    & 68.1\% / 61.5\% & 67.6\% / 58.4\% & 72.8\% / 57.0\% \\
    \quad 6--10
    & 54.3\% / 48.5\% & 70.4\% / 64.6\% & 75.7\% / 70.4\% \\
    \quad $>10$
    & 66.2\% / 89.4\% & 61.5\% / 50.5\% & 78.0\% / 76.8\% \\

    \bottomrule
  \end{tabular}
\end{table*}

\section{Bounded arbitration and calibration}
\label{sec:supp_arbitration}

\subsection{Properties of the bounded correction}
\label{sec:supp_bound_properties}

Here, $\mathcal{C}_t$ contains the candidates participating
in arbitration at the current call.
Priors, advantages, and scores follow Eqs.~(4)--(6)
of the main paper.

\begin{proposition}[Margin condition]
  \label{prop:supp_margin}
  Let $c_t^{(1)}$ be the most likely candidate in $\mathcal{C}_t$
  and $\Delta_t$ its log-likelihood margin over the second
  most likely candidate.
  If $\Delta_t>2\alpha$, ArbiterVLN executes $c_t^{(1)}$
  regardless of the critic outputs.
\end{proposition}

\begin{proof}
  Each correction lies in $[-\alpha,\alpha]$, so any score gap
  can shrink by at most $2\alpha$.
  The first stage therefore preserves $c_t^{(1)}$.
  If it is a move, its lead over every other move is at least
  $\Delta_t$, so the second stage also preserves it.
\end{proof}

This condition allows the adjustment bound to be calibrated
from policy margins (\cref{sec:supp_bound_calibration}).

\begin{proposition}[KL-regularized update]
  \label{prop:supp_kl_update}
  For any candidate costs $\hat q_t$ and $\beta>0$,
  the distribution maximizing
  \begin{equation}
    \mathbb{E}_{c\sim\tilde p}[-\hat q_t(c)]
    -\beta\,\mathrm{KL}(\tilde p\|p_t)
    \label{eq:supp_kl_objective}
  \end{equation}
  over distributions on $\mathcal{C}_t$ is
  \begin{equation}
    \tilde p(c)\propto
    p_t(c)\exp\!\left(A_t(c)/\beta\right).
    \label{eq:supp_kl_solution}
  \end{equation}
\end{proposition}

This is the standard solution of KL-regularized policy
improvement.
The expected cost under $p_t$ in $A_t(c)$ contributes the same
factor to every exponential weight and cancels during normalization.
For $\alpha>0$ and $|A_t(c)|\ll\tau$, our correction is
approximately $\alpha A_t(c)/\tau$.
With $\beta=\tau/\alpha$, the linearized score therefore matches
$\log\tilde p(c)$ up to a shared constant.

\begin{proposition}[Bounded distribution shift]
  \label{prop:supp_distribution_bound}
  For the bounded correction, define
  \begin{equation}
    \tilde p(c)\propto
    p_t(c)\exp\!\left(
      \alpha\tanh\!\left(A_t(c)/\tau\right)
    \right).
    \label{eq:supp_bounded_distribution}
  \end{equation}
  For any critic outputs and every candidate $c$,
  \begin{equation}
    \left|\log\frac{\tilde p(c)}{p_t(c)}\right|\leq2\alpha,
    \qquad
    \mathrm{KL}(\tilde p\|p_t)\leq2\alpha.
    \label{eq:supp_distribution_bound}
  \end{equation}
\end{proposition}

\begin{proof}
  The normalizer $Z$ is a weighted average of exponential terms
  in $[e^{-\alpha},e^\alpha]$, so $|\log Z|\leq\alpha$.
  Therefore,
  \[
    \log\frac{\tilde p(c)}{p_t(c)}
    =\alpha\tanh\!\left(A_t(c)/\tau\right)-\log Z
  \]
  lies in $[-2\alpha,2\alpha]$.
  Taking its expectation under $\tilde p$ gives the KL bound.
\end{proof}

At each stage, the highest-scoring candidate is also the most
probable candidate under the bounded auxiliary distribution
in \cref{eq:supp_bounded_distribution}.
The second stage uses the prior renormalized over move candidates.

\subsection{Calibrating the bound}
\label{sec:supp_bound_calibration}

\begin{table*}[t]
  \centering
  \caption{
    \textbf{Calibrated bounds $\alpha$, success rates, and intervention
    rates (\%) across calibration settings on R2R-CE val-unseen.}
    The row labeled $\rho=0$ is the original policy baseline.
    The row labeled $\rho=1$ uses $\alpha=10^9$.
    Bold entries indicate the shared setting $\rho^\ast=0.8$.
  }
  \label{tab:supp_rho_results}
  \small
  \setlength{\tabcolsep}{3pt}
  \renewcommand{\arraystretch}{1.15}
  \begin{tabular}{@{}lccccccccc@{}}
    \toprule
    & \multicolumn{3}{c}{$\alpha$}
    & \multicolumn{3}{c}{SR}
    & \multicolumn{3}{c}{Intervention rate} \\
    \cmidrule(lr){2-4}
    \cmidrule(lr){5-7}
    \cmidrule(l){8-10}
    $\rho$
    & Uni-NaVid & StreamVLN & CorrectNav
    & Uni-NaVid & StreamVLN & CorrectNav
    & Uni-NaVid & StreamVLN & CorrectNav \\
    \midrule

    0 (baseline)
    & --- & --- & ---
    & 52.83 & 56.82 & 65.36
    & --- & --- & --- \\

    0.2
    & 0.162 & 0.188 & 0.446
    & 53.27 & 56.93 & 66.34
    & 1.9 & 1.4 & 1.6 \\

    0.4
    & 0.344 & 0.439 & 1.186
    & 54.41 & 57.64 & 66.61
    & 4.0 & 3.2 & 4.2 \\

    0.6
    & 0.552 & 0.923 & 2.350
    & 55.61 & 59.60 & 67.05
    & 6.4 & 6.5 & 7.4 \\

    \textbf{0.8}
    & \textbf{0.836} & \textbf{1.733} & \textbf{4.173}
    & \textbf{55.23} & \textbf{61.17} & \textbf{67.97}
    & \textbf{10.1} & \textbf{11.8} & \textbf{11.9} \\

    0.95
    & 1.385 & 3.156 & 6.492
    & 55.17 & 61.12 & 67.21
    & 16.7 & 20.0 & 16.7 \\

    1 ($\alpha=10^9$)
    & $10^9$ & $10^9$ & $10^9$
    & 27.40 & 40.46 & 56.93
    & 66.9 & 65.1 & 64.7 \\

    \bottomrule
  \end{tabular}
\end{table*}

\begin{table*}[t]
  \centering
  \caption{
    \textbf{One bound applied to all three policies on R2R-CE
    val-unseen.}
    Bold entries mark each policy's calibrated bound at
    $\rho^\ast=0.8$.
    SR and intervention rates are in percent.
  }
  \label{tab:supp_shared_bound}
  \small
  \setlength{\tabcolsep}{5pt}
  \renewcommand{\arraystretch}{1.15}
  \begin{tabular}{@{}llcccc@{}}
    \toprule
    Policy & & $\alpha=0.836$ & $\alpha=1.733$ & $\alpha=2$ & $\alpha=4.173$ \\
    \midrule
    Uni-NaVid & SR
    & \textbf{55.23} & 53.21 & 53.00 & 50.93 \\
    & Intervention
    & \textbf{10.1} & 20.3 & 22.7 & 33.0 \\
    \midrule
    StreamVLN & SR
    & 58.73 & \textbf{61.17} & 61.23 & 61.72 \\
    & Intervention
    & 5.6 & \textbf{11.8} & 14.2 & 25.1 \\
    \midrule
    CorrectNav & SR
    & 67.10 & 66.94 & 67.59 & \textbf{67.97} \\
    & Intervention
    & 2.8 & 5.7 & 6.5 & \textbf{11.9} \\
    \bottomrule
  \end{tabular}
\end{table*}

\paragraph{Calibration data.}
We use the training rollouts in \cref{sec:supp_training}.
The margin at each call is computed over all scored candidates,
and candidates ending in \texttt{STOP} are part of this set.
The bound is half the empirical $\rho$-quantile of these margins
(Eq.~(8) of the main paper).
\Cref{tab:supp_rho_results} lists the resulting bounds.
The median training margins are 0.89 for Uni-NaVid,
1.29 for StreamVLN, and 3.41 for CorrectNav.

\paragraph{Selecting the shared quantile.}
We selected $\rho^\ast$ in an early StreamVLN study on R2R-CE
training episodes from 18 scenes held out when training
an earlier Move Critic.
For each call, we formed the distribution in
\cref{eq:supp_bounded_distribution} over move candidates
and measured the negative log-likelihood of the candidate
with the lowest simulator cost.
The mean was lowest at $\alpha=2$ and nearly unchanged
between $\alpha=1.5$ and $\alpha=3$.
On the R2R-CE part of the StreamVLN training rollouts,
$\alpha=2$ corresponds to $\rho=0.8$.
We fixed $\rho^\ast=0.8$ and recomputed the final bounds
from each policy's combined R2R-CE and English RxR-CE
training rollouts.

\paragraph{Margins at test time.}
Calibration places 80\% of the training calls at $\Delta_t\leq2\alpha$.
On R2R-CE val-unseen, the fractions are 84.6\% for Uni-NaVid,
68.3\% for StreamVLN, and 73.0\% for CorrectNav.

\subsection{Complete results for the quantile ablation}
\label{sec:supp_rho_results}

\begin{table}[t]
  \centering
  \caption{
    \textbf{Bounded arbitration and linear fusion on R2R-CE
    val-unseen.}
    Linear fusion uses $\lambda=\alpha/\tau$ with the calibrated
    bound of each policy.
    Leads $>2\alpha$ is the share of interventions at which the most
    likely candidate led the second by more than $2\alpha$.
    All values are in percent.
    Uni-NaVid uses the 1,836 common episodes.
  }
  \label{tab:supp_linear_fusion}
  \small
  \setlength{\tabcolsep}{3pt}
  \renewcommand{\arraystretch}{1.15}
  \begin{tabular}{@{}llcccc@{}}
    \toprule
    Policy & Rule & SR & SPL & Interv. & Leads $>2\alpha$ \\
    \midrule
    Uni-NaVid & Bounded & 55.23 & 50.42 & 10.1 & 0.0 \\
              & Linear  & 52.67 & 47.32 & 17.1 & 19.0 \\
    \midrule
    StreamVLN & Bounded & 61.17 & 53.82 & 11.8 & 0.0 \\
              & Linear  & 60.63 & 53.91 & 14.7 & 3.9 \\
    \midrule
    CorrectNav & Bounded & 67.97 & 63.81 & 11.9 & 0.0 \\
               & Linear  & 68.30 & 63.91 & 14.4 & 1.8 \\
    \bottomrule
  \end{tabular}
\end{table}

\Cref{tab:supp_rho_results} gives the values plotted in Fig.~4
of the main paper, together with the intervention rates defined
in \cref{sec:supp_policy}.
At every evaluated $\rho$, the intervention rates of the three
policies differ by at most 3.3 percentage points.

\subsection{Shared bounds across policies}
\label{sec:supp_shared_bound}

The shared quantile gives each policy its own bound.
We test whether one bound could serve all three policies instead.
We apply the calibrated bound of each policy to the other two.
We also apply $\alpha=2$, the bound selected in the early StreamVLN
study (\cref{sec:supp_bound_calibration}).
All other settings are unchanged (\cref{tab:supp_shared_bound}).

No single bound suits all three policies.
Uni-NaVid loses 2.0--4.3 points at the larger bounds.
StreamVLN loses 2.4 points at the bound of Uni-NaVid.
CorrectNav loses 0.4--1.0 points at the smaller bounds.
Averaged over the three policies, SR is 60.2--60.6\% with any shared
bound and 61.5\% with the calibrated bounds.

The intervention rate grows with the bound for every policy.
StreamVLN keeps its SR at larger bounds.
At $\alpha=4.173$, which corresponds to $\rho\approx0.98$ on its
training margins, it intervenes twice as often as at its calibrated
bound and reaches a similar SR.
This matches the quantile ablation.
Beyond $\rho^\ast$, more interventions bring no further gain in SR
(\cref{tab:supp_rho_results}).

\subsection{Comparison with linear fusion}
\label{sec:supp_linear_fusion}

\begin{table*}[t]
  \centering
  \caption{
    \textbf{Paired episode outcomes on R2R-CE and RxR-CE val-unseen.}
    Recovered episodes fail with the policy alone and succeed
    with ArbiterVLN; lost episodes do the opposite.
    SR is in percent and $\Delta$SR in points.
    Confidence intervals come from 10,000 paired bootstrap
    resamples over episodes.
  }
  \label{tab:supp_paired_outcomes}
  \small
  \setlength{\tabcolsep}{3pt}
  \renewcommand{\arraystretch}{1.15}
  \begin{tabular}{@{}llrrrrrrl@{}}
    \toprule
    Policy
    & Dataset
    & Episodes
    & \shortstack{Baseline\\SR}
    & \shortstack{ArbiterVLN\\SR}
    & Recovered
    & Lost
    & Net
    & $\Delta$SR [95\% CI] \\
    \midrule

    Uni-NaVid
    & R2R-CE & 1,836 & 52.83 & 55.23
    & 216 & 172 & +44
    & +2.40 [+0.27, +4.52] \\

    StreamVLN
    & R2R-CE & 1,839 & 56.82 & 61.17
    & 256 & 176 & +80
    & +4.35 [+2.18, +6.53] \\

    CorrectNav
    & R2R-CE & 1,839 & 65.36 & 67.97
    & 150 & 102 & +48
    & +2.61 [+0.92, +4.30] \\

    \midrule

    Uni-NaVid
    & RxR-CE & 3,669 & 56.06 & 58.00
    & 411 & 340 & +71
    & +1.94 [+0.46, +3.43] \\

    StreamVLN
    & RxR-CE & 3,669 & 54.57 & 58.11
    & 530 & 400 & +130
    & +3.54 [+1.91, +5.18] \\

    CorrectNav
    & RxR-CE & 3,669 & 69.83 & 72.91
    & 353 & 240 & +113
    & +3.08 [+1.77, +4.39] \\

    \bottomrule
  \end{tabular}
\end{table*}

\begin{figure*}[t]
  \centering
  \includegraphics[width=\textwidth]{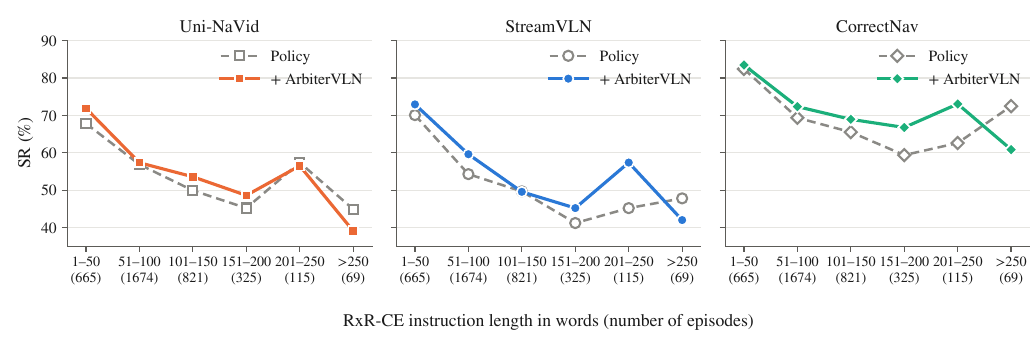}
  \caption{
    \textbf{SR by instruction length on RxR-CE val-unseen (English).}
    Each panel compares one policy alone with the same policy
    under ArbiterVLN at its calibrated bound.
  }
  \label{fig:supp_instruction_length}
\end{figure*}

We compare the bounded rule with linear fusion:
\begin{equation}
  S_t(c)=\ell_t(c)+\lambda A_t(c).
  \label{eq:supp_linear_fusion}
\end{equation}
For each policy, we set $\lambda=\alpha/\tau$ with its calibrated
bound, so that the two rules give approximately the same correction
for small advantages.
This gives $\lambda=0.209$ for Uni-NaVid, $0.433$ for StreamVLN,
and $1.043$ for CorrectNav.
Both stages use the linear correction.
All other settings are unchanged.
We evaluate all three policies on R2R-CE val-unseen
(\cref{tab:supp_linear_fusion}).

For StreamVLN and CorrectNav, the two rules reach similar SR and SPL.
For Uni-NaVid, linear fusion lowers SR by 2.56 points and SPL by 3.10 points.
The two rules differ mainly when the critics produce a large
advantage, where the bound caps the correction.
Uni-NaVid has the smallest calibrated bound, so the cap is active
most often for this policy.
In 19.0\% of its linear interventions, the policy lead exceeds
$2\alpha$, compared with 3.9\% for StreamVLN and 1.8\% for CorrectNav.
The bounded rule never overturns such a lead (\cref{prop:supp_margin})
and intervenes less often for all three policies.
This margin condition also allows $\alpha$ to be calibrated from
policy margins.
The linear correction grows without bound as the advantage increases
and cannot give such a guarantee.

\section{Additional quantitative results}
\label{sec:supp_additional_results}

\paragraph{Paired outcomes.}
\Cref{tab:supp_paired_outcomes} compares the outcome of every
episode with and without ArbiterVLN.
In all six settings, ArbiterVLN recovers more failed episodes than
it loses successful ones, and the 95\% confidence intervals of the
SR gains all exclude zero.
The Uni-NaVid baseline and ArbiterVLN runs use independent action
sampling, so their paired outcomes include sampling variability.

\paragraph{Instruction length.}
\Cref{fig:supp_instruction_length} groups the RxR-CE episodes
by instruction length.
Up to 250 words, ArbiterVLN improves SR in most bins for all
three policies.
The largest gains appear for instructions of 201--250 words
with StreamVLN and CorrectNav.
For instructions longer than 250 words (69 episodes), SR drops
for all three policies.
Very long instructions remain a challenge for ArbiterVLN.

\section{Qualitative analysis}
\label{sec:supp_qualitative}

\begin{figure*}[t]
  \centering
  \includegraphics[width=\textwidth]{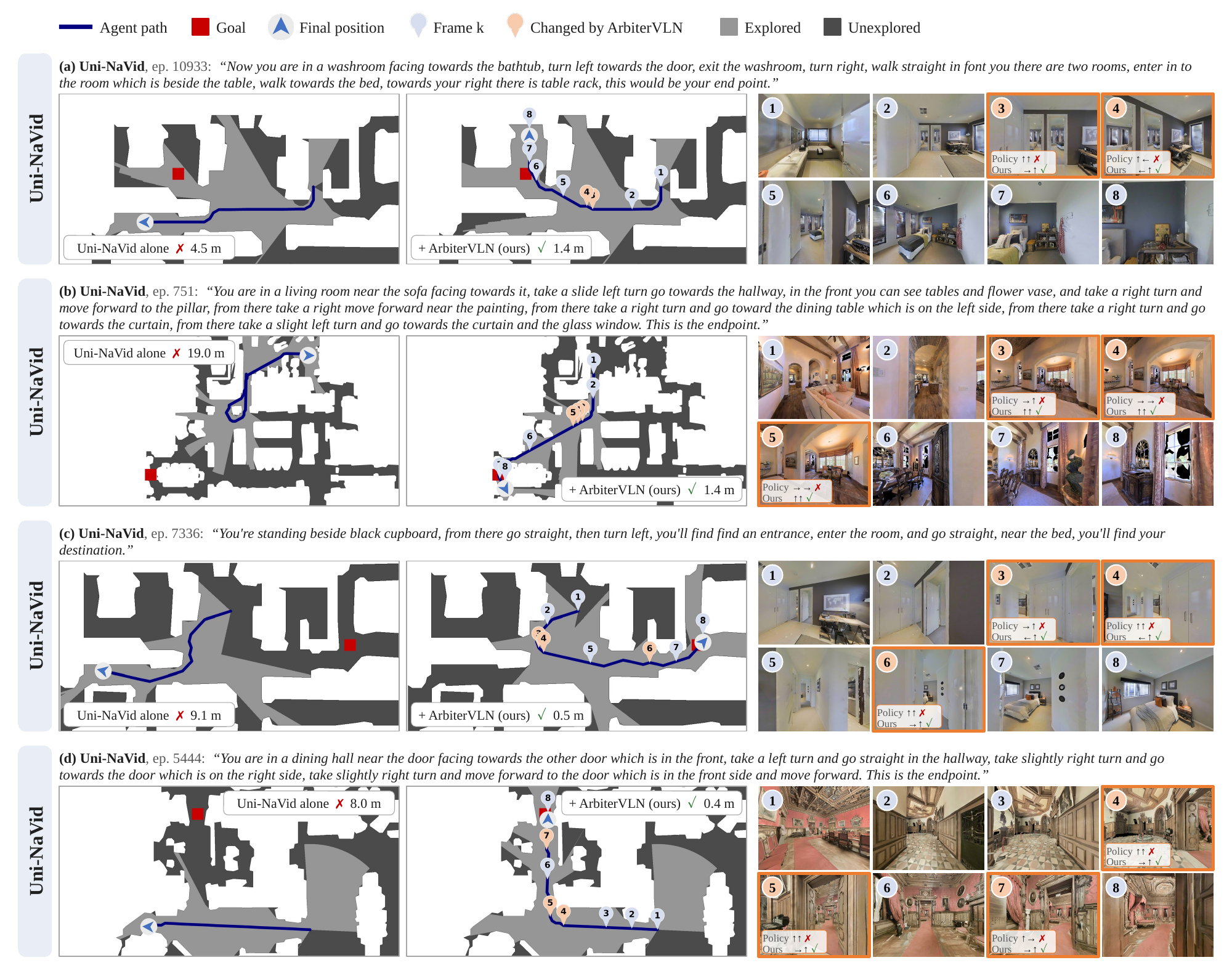}
  \caption{
    \textbf{Uni-NaVid examples on RxR-CE val-unseen.}
    Each row shows the instruction, top-down maps of the policy
    alone and with ArbiterVLN labeled with the final distance
    to the goal, and eight frames of the ArbiterVLN run numbered
    as the map markers.
    Orange frames and markers indicate calls where ArbiterVLN
    executes a chunk other than the policy proposal;
    insets compare the two chunks.
  }
  \label{fig:supp_rxr_uninavid}
\end{figure*}

\begin{figure*}[t]
  \centering
  \includegraphics[width=\textwidth]{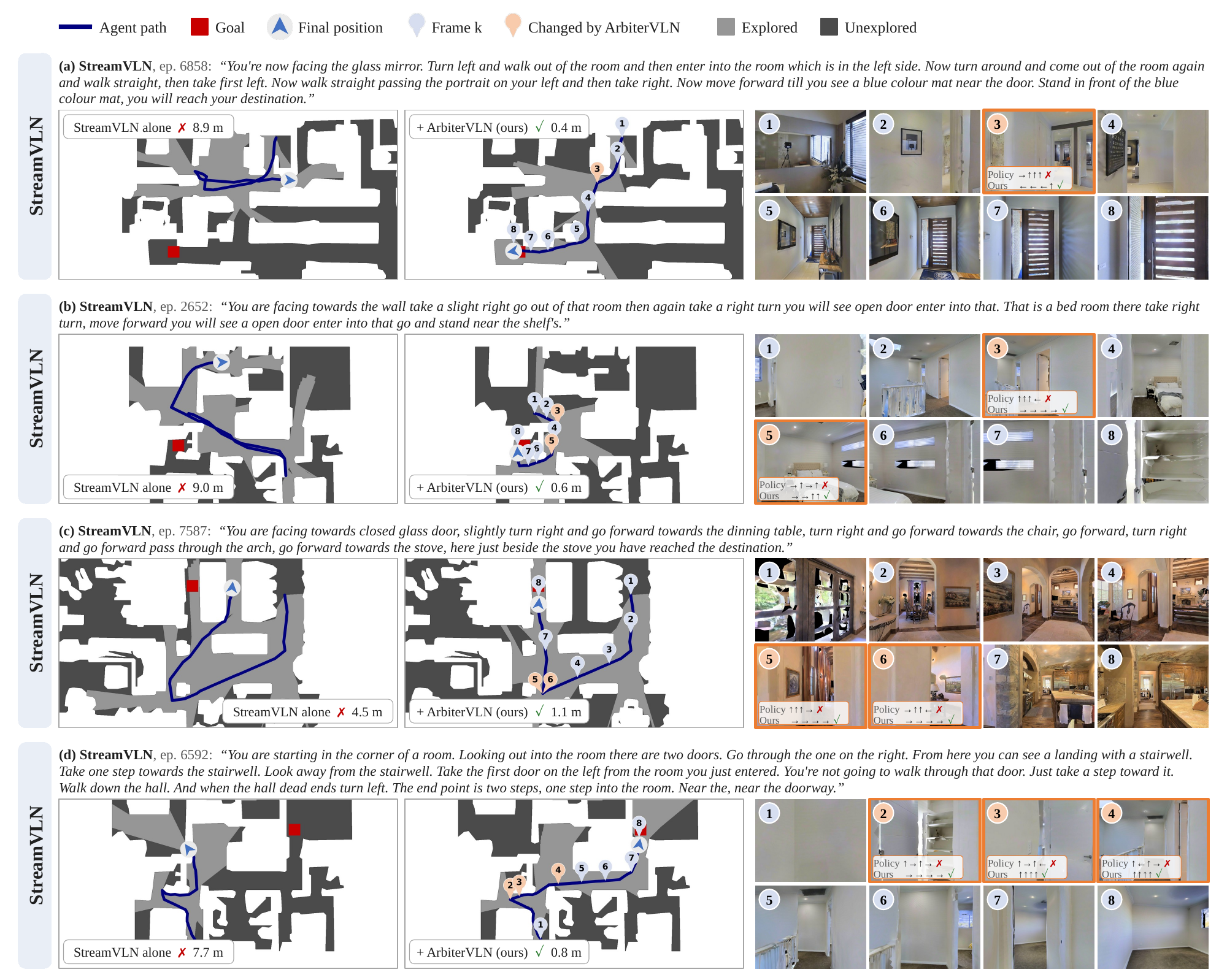}
  \caption{
    \textbf{StreamVLN examples on RxR-CE val-unseen.}
    The format follows \cref{fig:supp_rxr_uninavid}.
  }
  \label{fig:supp_rxr_streamvln}
\end{figure*}

\begin{figure*}[t]
  \centering
  \includegraphics[width=\textwidth]{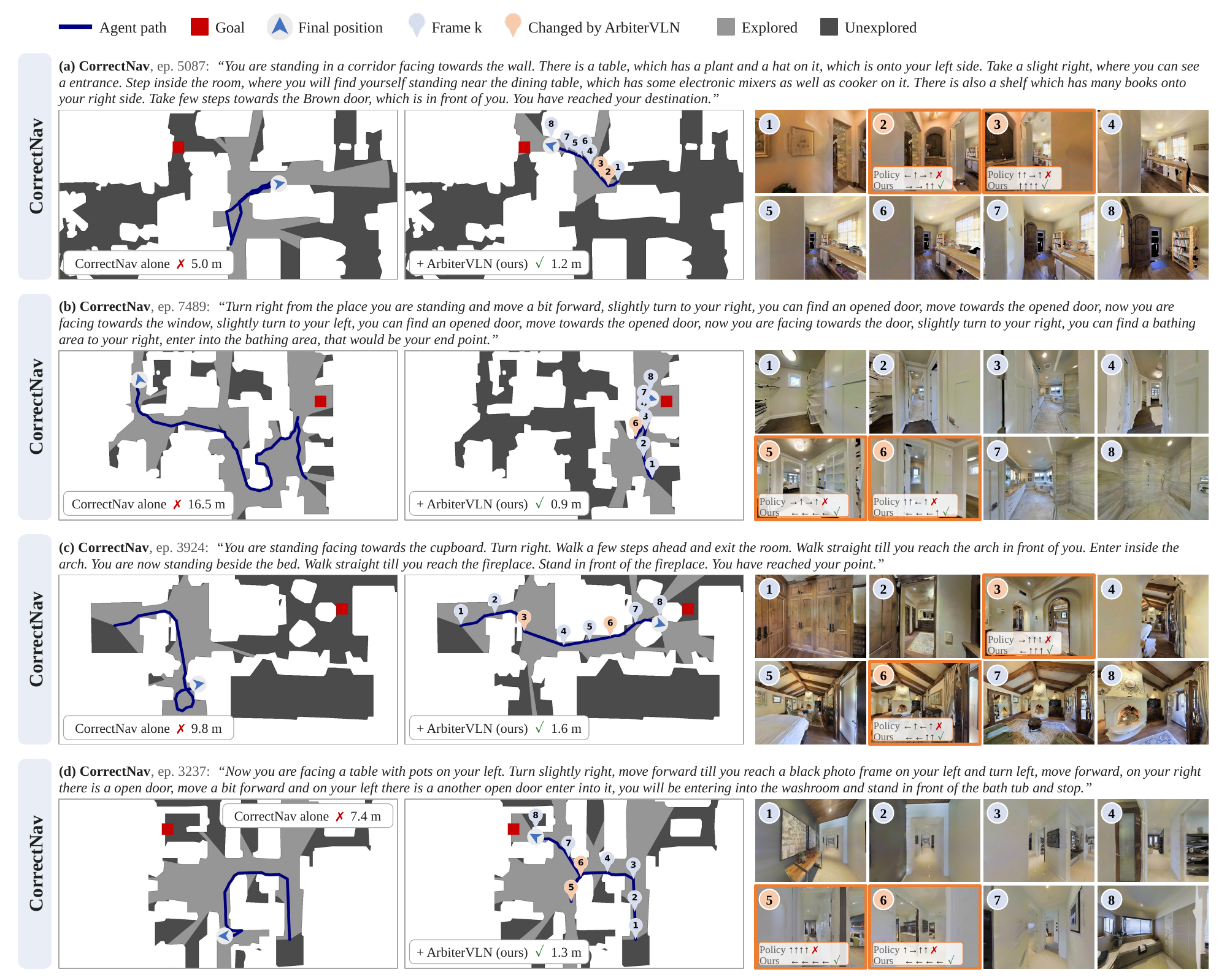}
  \caption{
    \textbf{CorrectNav examples on RxR-CE val-unseen.}
    The format follows \cref{fig:supp_rxr_uninavid}.
  }
  \label{fig:supp_rxr_correctnav}
\end{figure*}

\begin{figure*}[t]
  \centering
  \includegraphics[width=\textwidth]{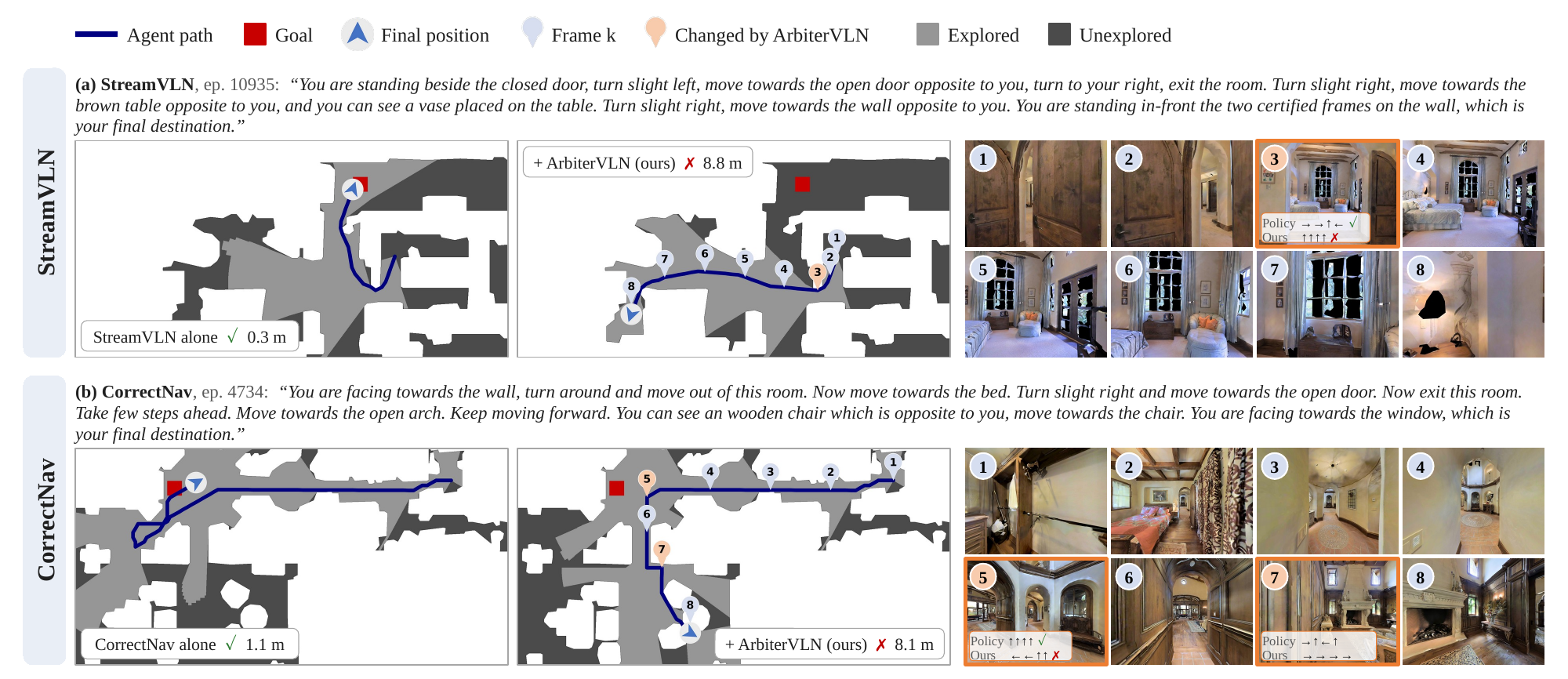}
  \caption{
    \textbf{Failure cases on RxR-CE val-unseen.}
    In each row, the policy alone succeeds, and ArbiterVLN fails
    after replacing a correct move proposal.
    The format follows \cref{fig:supp_rxr_uninavid}.
  }
  \label{fig:supp_failure_cases}
\end{figure*}

\Cref{fig:supp_rxr_uninavid,fig:supp_rxr_streamvln,fig:supp_rxr_correctnav}
show RxR-CE val-unseen episodes in which the policy alone fails
and ArbiterVLN succeeds.
\Cref{fig:supp_failure_cases} shows two episodes in which the
opposite happens.
For Uni-NaVid, the policy-alone runs shown here are reruns
with the same random seed as the ArbiterVLN run.
The two runs of every example are therefore identical until
the first replacement.
In the failure cases, ArbiterVLN overrides a correct move proposal
of the policy, and the resulting detour leads the agent away
from the goal.

\section{Real-robot example}
\label{sec:supp_real_robot}

\begin{figure*}[t]
  \centering
  \includegraphics[width=\textwidth]{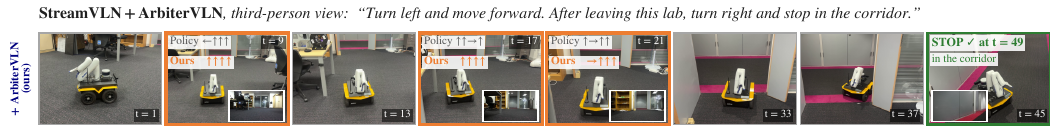}
  \caption{
    \textbf{An ArbiterVLN run on Jackal.}
    Frames come from an external camera, and $t$ is the action index.
    Orange frames mark calls at which ArbiterVLN executes a chunk
    other than the policy proposal; the upper inset compares
    the two chunks, and the lower-right inset shows the robot
    camera view.
    ArbiterVLN replaces turns with straight movement at $t=9$
    and $t=17$ and selects a right turn followed by forward
    movement at $t=21$.
    The robot then leaves the laboratory, turns right, and stops
    in the corridor at $t=49$.
    The final panel pairs the external view at $t=45$ with
    the robot camera view at the stop at $t=49$.
  }
  \label{fig:supp_real_robot}
\end{figure*}

The real-robot runs use the same StreamVLN checkpoint and arbitration
settings as in simulation ($\alpha=1.733$, $\tau=4$).
Both critics are trained only on simulation data.
One RTX 3090 GPU runs StreamVLN and the Stop Critic,
and the other runs the Move Critic.
\Cref{fig:supp_real_robot} shows one run in which ArbiterVLN
changes the proposal of the policy three times.

\end{document}